%% file: main.tex
\documentclass{article} % For LaTeX2e
\usepackage{iclr2027_conference,times}

\input{math_commands.tex}

\usepackage[utf8]{inputenc} % allow utf-8 input
\usepackage[T1]{fontenc}    % use 8-bit T1 fonts
\usepackage{hyperref}       % hyperlinks
\usepackage{url}            % simple URL typesetting
\usepackage{booktabs}       % professional-quality tables
\usepackage{amsfonts}       % blackboard math symbols
\usepackage{amssymb}        % for \varnothing
\usepackage{nicefrac}       % compact symbols for 1/2, etc.
\usepackage{microtype}      % microtypography
\usepackage{xcolor}         % colors
\usepackage{multirow}      % for multirow cells in tables

\usepackage{subcaption}
\usepackage{graphicx}

\usepackage{wrapfig}
\usepackage{algorithm}
\usepackage{algorithmic}

\usepackage{adjustbox}
\usepackage{fvextra}

\usepackage[most]{tcolorbox}
\DefineVerbatimEnvironment{verbatim}{Verbatim}{breaklines=true,breakanywhere=true,fontsize=\small}
\usepackage{xcolor}

\definecolor{promptbg}{rgb}{0.94, 0.96, 1.0} % 极浅的蓝色
\definecolor{responsebg}{rgb}{0.94, 0.98, 0.94} % 极浅的绿色

\newtcolorbox{promptbox}[1][]{
    colback=promptbg,
    colframe=blue!65!black, % 深蓝色边框
    fonttitle=\bfseries,
    title=Prompt,
    enhanced,
    sharp corners=downhill, % 不规则圆角设计
    arc=3mm,
    boxrule=1pt,
    left=4mm, right=4mm, top=2mm, bottom=2mm,
    breakable, % 允许跨页，这对附录长对话非常重要
    #1
}

\newtcolorbox{responsebox}[1][]{
    colback=responsebg,
    colframe=teal!60!green!60!black, % 深蓝绿色边框
    fonttitle=\bfseries,
    title=Response,
    enhanced,
    sharp corners=uphill, % 与 Prompt 对称的不规则圆角
    arc=3mm,
    boxrule=1pt,
    left=4mm, right=4mm, top=2mm, bottom=2mm,
    breakable, % 允许跨页
    #1
}
\title{LEAP: LLM-Empowered\\
Adaptive Portfolio Discovery for\\
Instance-Aware MILP Configuration}

\author{
Ruohong Liu \\
University of Oxford \\
Oxford, UK \\
\texttt{ruohong.liu@eng.ox.ac.uk}
\And
Xuan He \\
HKUST (Guangzhou) \\
Guangzhou, China \\
\texttt{xhe085@connect.hkust-gz.edu.cn}
\AND
Yuxin Pan \\
City University of Hong Kong \\
Hong Kong, China \\
\texttt{yuxin.pan@connect.ust.hk}
\And
Jack Umenberger \\
University of Oxford \\
Oxford, UK \\
\texttt{jack.umenberger@eng.ox.ac.uk}
}

\iclrfinalcopy % Uncomment for camera-ready version, but NOT for submission.
\begin{document}

\maketitle

\begin{abstract}
We study instance-aware solver configuration for mixed-integer linear programs (MILPs). Modern MILP solvers expose numerous tunable parameters, and different instances within the same problem family can benefit from different configurations. Portfolio-based approaches exploit this variation by discovering a set of complementary configurations in advance and selecting an appropriate configuration from this portfolio for each new instance. However, portfolio discovery requires expensive solver evaluations over large configuration spaces, while conventional configurators primarily rely on numerical performance feedback without directly leveraging solver parameter semantics or problem-family knowledge. To address this limitation, we propose \textbf{LEAP} (\underline{L}LM-\underline{E}mpowered \underline{A}daptive \underline{P}ortfolio Discovery), which integrates semantic guidance into numerical search. An LLM \emph{Initializer} proposes starting configurations using problem descriptions and parameter semantics, while an LLM \emph{Refiner} uses portfolio performance and search feedback to adaptively focus or expand a working subspace within a fixed base configuration space, guiding an existing model-based configurator to search for configurations that improve the current portfolio. At deployment, a lightweight GNN selector, with no LLM calls or configuration search, selects the configuration with the lowest predicted solving cost for each incoming instance.
Experiments on MILP benchmarks demonstrate solving-time reductions of up to 43.2\% and 94.7\% over the default SCIP and Gurobi configurations, respectively. Ablations demonstrate the benefits of knowledge-guided initialization and adaptive
working-subspace refinement for discovering higher-quality configuration portfolios. Our code is publicly available at \url{https://github.com/RuohLiuq/LEAP}.

\end{abstract}

\section{Introduction}
\input{Introduction}
\label{Section:Introduction}

\section{Literature Review}
\input{Literature}
\label{Section:Literature}

\section{Adaptive Portfolio Discovery Framework}
\input{Problem}
\label{Section:Problem}

\section{LLM-Empowered Portfolio Discovery}
\label{Section:Methodology_Discovery}
\input{Methodology_Discovery}

%\section{Online Adaptive Configuration Selection via Contextual Bandits}
%\input{Methodology_Selection}
%\label{Section:Methodology_Selection}

\section{Experimental Results}
\input{Experiment}
\label{Section:Experiment}

%\section{Conclusion and Future Work}
\section{Conclusions}
\label{Section:Conclusion}

In this work, we propose LEAP, an LLM-empowered adaptive portfolio
discovery framework for MILP solver configuration. LEAP uses problem descriptions and parameter semantics to generate initial configurations and iteratively refines the search subspace within a fixed base configuration space based on portfolio performance and search feedback, guiding numerical search toward complementary configurations. Experiments with SCIP and Gurobi show that the discovered portfolios deliver broad solving-time improvements through downstream selection; ablation studies further demonstrate the contributions of initialization and refinement to portfolio quality. Cross-scale experiments show that source-discovered portfolios retain their performance advantages on larger instances, while additional discovery iterations and search budget yield further gains on the evaluated benchmarks. These results highlight the value of problem knowledge and parameter semantics in complementing numerical performance feedback for solver configuration portfolio discovery. We discuss the limitations of our work in Appendix~\ref{Appendix:limitations_and_impacts}.
%\section*{References} % 手动写标题，确保不带编号

\newpage

\section*{AI Use Statement}

Generative AI tools were used during this research and manuscript preparation to improve the clarity and organization of the manuscript and polish the language. Separately, LEAP incorporates an LLM for configuration initialization and search-space refinement. This use is part of the proposed method and is documented in the main text and appendices. All experimental results and scientific claims were checked by the authors, and all AI-assisted text was reviewed and revised before submission. The authors take full responsibility for the final content of the paper, including all text, claims, code, and artifacts produced with the assistance of generative AI.

\section*{Reproducibility Statement}

The main paper describes the task formulation, proposed method, benchmarks, baselines, and overall experimental setup. Appendix~\ref{Appendix:Experiment Setups} provides detailed configuration spaces, implementation settings, computational costs, and evaluation protocols, while Appendix~\ref{Appendix:Benchmarks} describes the datasets and splits. Appendices~\ref{Appendix:Algorithm} and~\ref{Appendix:LLM Prompt Example} provide the complete discovery procedure and LLM prompts needed to reproduce the reported results.

\bibliography{iclr2027_conference}
\bibliographystyle{iclr2027_conference}

\newpage
\appendix
\input{Appendix}

\end{document}

%% file: math_commands.tex
\usepackage{amsmath,amsfonts,bm}

\def\eqref#1{equation~\ref{#1}}
\def\1{\bm{1}}

\DeclareMathAlphabet{\mathsfit}{\encodingdefault}{\sfdefault}{m}{sl}
\SetMathAlphabet{\mathsfit}{bold}{\encodingdefault}{\sfdefault}{bx}{n}

%% file: Introduction.tex
Many real-world decision problems are naturally modeled as mixed-integer linear programs (MILPs). In applications such as hybrid model predictive control~\citep{richards2005mixed,frick2019low,marcucci2020warm}, dynamic vehicle routing~\citep{dondo2006milp,ozbaygin2019iterative,andersen2024reoptimisation}, unit commitment~\citep{morales2013tight,gentile2017tight,he2024fast}, and production planning~\citep{wolsey1997mip,cedillo2020production,dunke2023exact}, practitioners repeatedly solve related instances from the same problem class or modeling template. Although such instances share high-level formulations, they can differ in scale, constraint structure, sparsity patterns, and numerical data, making different solver configurations preferable for different instances.

Modern MILP solvers expose numerous configurable parameters controlling components such as presolving, heuristics, cutting planes, and branching strategies, whose settings can substantially affect computational efficiency~\citep{li2025benloc}. Automatically selecting suitable parameter values is typically formulated as an \emph{algorithm configuration} problem. Despite substantial progress in configuring MILP solvers~\citep{li2023learning,patel2024progressively,liu2024l2p}, two important challenges remain. First, configuration preferences vary across instances. A single configuration optimized for average performance over a problem family may not fully exploit this variation. Portfolio-based approaches such as Hydra~\citep{xu2011hydra}
address this challenge by constructing complementary configurations
that perform well on different instances and selecting among them
for new instances. Second, discovering such portfolios remains computationally expensive. Large parameter spaces and costly evaluations across multiple instances restrict the amount of exploration possible within a finite budget. Even model-based configurators primarily learn from numerical performance observations, without directly exploiting parameter semantics or problem-family knowledge.

This limitation motivates the following question: \emph{How can problem-family knowledge and solver parameter semantics improve the discovery of complementary configurations for instance-aware MILP solving?} To address this question, we propose \textbf{LEAP} (\underline{L}LM-\underline{E}mpowered
\underline{A}daptive \underline{P}ortfolio Discovery), a configuration portfolio discovery method that integrates LLM-based semantic guidance into numerical search.
LEAP introduces two complementary LLM roles into a Hydra-style
iterative search procedure. The \emph{Initializer} proposes starting configurations using
problem descriptions and parameter semantics.
The \emph{Refiner} uses the current portfolio's performance and
historical search feedback to adapt a working subspace within
a fixed base configuration space, supplying the search domain
for the next complementary-configuration search performed by
an existing configurator such as SMAC.
For each new instance, a trained GNN selects a configuration
from the discovered portfolio with the lowest predicted solving cost, without additional LLM calls or configuration search.

Our main contributions are threefold:
(i) We propose LEAP, an LLM-empowered adaptive portfolio
discovery framework for instance-aware MILP configuration,
incorporating initial candidate generation and working-subspace
adaptation into iterative complementary-configuration search.
(ii) We design two complementary LLM roles:
an Initializer that proposes configurations using problem
descriptions and parameter semantics, and a Refiner that uses
portfolio performance and search feedback to adapt the working
subspace within a fixed base configuration space.
(iii) Extensive experiments with SCIP and Gurobi demonstrate
solving-time reductions of up to $43.2\%$ and $94.7\%$ over
their respective default configurations. Ablations demonstrate the
contributions of both LLM roles to portfolio quality;
cross-scale experiments further show that the discovered
portfolios deliver solving-time gains on larger instances
without additional configuration search or selector retraining.

%% file: Literature.tex
\paragraph{Algorithm Configuration.}
Algorithm configuration methods can be broadly divided into instance-agnostic and instance-aware approaches.
Instance-agnostic methods, including ParamILS, irace, GGA, and SMAC, seek a single configuration that performs well over a target instance set~\citep{hutter2009paramils,lopez2016irace,ansotegui2009gender,hutter2011sequential}.
However, heterogeneous MILP instances may favor different parameter settings, making a single configuration a compromise across diverse requirements.
Instance-aware approaches adapt configurations to individual instances or instance groups.
ISAC clusters instances using hand-crafted features and tunes one configuration per cluster~\citep{kadioglu2010isac}, while Hydra-MIP iteratively builds a portfolio of complementary configurations and learns an instance-level selector~\citep{xu2011hydra}.
Although these approaches exploit instance heterogeneity, portfolio construction requires repeated configuration search and solver evaluations.
Under limited budgets, exploring large parameter spaces remains costly, particularly when problem knowledge and parameter semantics are not explicitly incorporated into the search.
Moreover, hand-crafted features may provide an incomplete representation of MILP structure, motivating learned representations for configuration selection.

\paragraph{Learning-based MILP Solver Configuration.}
Learning-based approaches support instance-dependent configuration through candidate selection or direct parameter prediction.
For candidate selection, GNN-based methods predict configuration performance from bipartite graph representations of MILP instances~\citep{valentin2022instance}.
DGCAC learns graph embeddings through an auto-encoder, clusters instances, and tunes a configuration for each group~\citep{song2023instance}.
Other approaches transfer configurations from nearby instances in a learned metric space~\citep{hosny2024automatic} or select settings for specific components such as separators~\citep{li2023learning}.
These methods improve instance--configuration matching, but their performance also depends on the quality and
diversity of the configurations available for selection.

Direct prediction instead maps instance representations to solver decisions.
L2P-MIP predicts instance-specific presolving settings~\citep{liu2024l2p}, while multi-task representation learning supports solver-configuration
prediction through shared MILP representations~\citep{cai2025multi}. Unlike portfolio-based selection, these methods learn instance-conditioned
solver decisions directly rather than selecting only from an explicitly constructed portfolio. However, the predicted decisions need not correspond to complete configurations that were explicitly evaluated during offline search.

\paragraph{LLM-enhanced Optimization.}
LLMs provide opportunities to incorporate semantic knowledge into optimization with expensive black-box evaluations.
LLAMBO explores LLM-based initialization, surrogate modeling, and candidate sampling within Bayesian optimization~\citep{liu2024large}, while SLLMBO uses evaluation feedback to adapt hyperparameter search~\citep{mahammadli2024sequential}.
For MILP solver configuration, \citet{lawless2025llms} use problem descriptions and separator information to generate candidate separator configurations, which are subsequently aggregated and selected.
This work demonstrates the value of semantic guidance for cold-start configuration, while focusing on separator settings and LLM-generated candidates.
It leaves room to investigate how semantic reasoning can guide iterative numerical search across multiple solver components.

LEAP combines LLM-guided initialization with SMAC-based configuration search~\citep{hutter2011sequential,lindauer2022smac3}.
Portfolio performance and search history guide adaptation of the working subspace within a fixed base configuration space, while a portfolio-aware objective guides the discovery of complementary configurations.
A GNN then predicts configuration costs for instance-level selection from the empirically evaluated portfolio.

%% file: Problem.tex
In this section, we introduce the MILP formulation and present
an adaptive portfolio discovery framework under a limited search budget.

\paragraph{Problem Setup.}
An MILP problem takes the form
\begin{equation}\label{equation:MILP}
\min_{\boldsymbol{z}\in\mathbb{R}^n}
\ \boldsymbol{c}^{\top}\boldsymbol{z}
\quad \text{s.t.}\quad
\boldsymbol{A}\boldsymbol{z}\circ\boldsymbol{b},\quad
\boldsymbol{l}\leq\boldsymbol{z}\leq\boldsymbol{u},\quad
z_j\in\mathbb{Z}\ \forall j\in\mathbb{I}.
\end{equation}
where $\boldsymbol{A}\in\mathbb{Q}^{m\times n}$,
$\boldsymbol{c}\in\mathbb{Q}^n$, and
$\boldsymbol{b}\in\mathbb{Q}^m$ denote the constraint matrix,
objective coefficients, and constraint right-hand sides, respectively.
The variable bounds satisfy
$l_j\in\mathbb{Q}\cup\{-\infty\}$ and
$u_j\in\mathbb{Q}\cup\{+\infty\}$.
The relation $\circ$ applies row-wise, with
$\circ_i\in\{\leq,=,\geq\}$ for $i=1,\ldots,m$.
The index set $\mathbb{I}\subseteq\{1,\ldots,n\}$
specifies the integer variables.

We consider heterogeneous MILP instances from a specific problem
family, with instance space $\mathcal{X}$.
These instances share a formulation template but differ in their
input data, such as $\boldsymbol{c}$, $\boldsymbol{b}$, and
$\boldsymbol{A}$, and problem size $(m,n)$, resulting in different
solving difficulties and configuration requirements.

For each of $M$ selected solver parameters, we specify a finite
set of admissible values $\mathcal{S}_i$.
The fixed base configuration space is their Cartesian product,
$\mathcal{S}=\mathcal{S}_1\times\cdots\times\mathcal{S}_M$.
A complete configuration is denoted by $s\in\mathcal{S}$, with
$[s]_i\in\mathcal{S}_i$ specifying its value for parameter $i$;
all remaining solver parameters are held fixed.
Let $c(s,x)$ denote the solving cost of applying configuration $s$
to instance $x\in\mathcal{X}$.
We focus on solving time, with time limits and timeout handling
specified in the experimental setup.

\paragraph{Adaptive Portfolio Discovery.}
Instance heterogeneity motivates discovering a small portfolio
$\mathcal{P}\subseteq\mathcal{S}$ whose configurations complement
one another across a discovery dataset $\mathcal{D}_{\text{search}}$.
Let $c(\mathcal{P},x)=\min_{s'\in\mathcal{P}}c(s',x)$ denote the
best cost attained by the portfolio on instance $x$.
Following the portfolio-aware search mechanism of
Hydra~\citep{xu2011hydra}, discovery starts from initial candidates
and iteratively searches for configurations that improve the
current portfolio. Step~1 is performed once, followed by
Steps~2--4 for $R$ iterations.

\textbf{Step 1: Portfolio Initialization.}
Given initial candidates
$s_1^{(0)},\ldots,s_{N_{\mathrm{init}}}^{(0)}\in\mathcal{S}$,
we start with the default configuration and evaluate each candidate
on $\mathcal{D}_{\text{search}}$, sequentially admitting those that
reduce the current portfolio cost.
This yields the initial portfolio $\mathcal{P}^{(0)}$ and
evaluation history $\mathcal{H}^{(0)}$.

\textbf{Step 2: Working-Subspace Specification.}
At iteration $r$, the current portfolio $\mathcal{P}^{(r-1)}$,
search history $\mathcal{H}^{(r-1)}$, and previous working subspace
$\mathcal{S}^{(r-1)}$ inform the choice of the next working subspace
$\varnothing\neq\mathcal{S}^{(r)}\subseteq\mathcal{S}$,
with $\mathcal{S}^{(0)}=\mathcal{S}$.
The base space remains fixed, while the working subspace may
be restricted or expanded by restoring previously excluded values.

\textbf{Step 3: Complementary Configuration Search.}
Within $\mathcal{S}^{(r)}$, an algorithm configurator searches
under a given budget to minimize
$\sum_{x\in\mathcal{D}_{\text{search}}}
c_{\mathrm{eval}}(s,x\mid\mathcal{P}^{(r-1)})$
and returns a candidate $s^{(r)}$, where
$c_{\mathrm{eval}}(s,x\mid\mathcal{P})
=\min\{c(s,x),c(\mathcal{P},x)\}$.
Thus, a candidate only needs to improve the current portfolio
on a subset of instances, rather than be the best standalone
configuration on average.

\textbf{Step 4: Portfolio and History Update.}
We evaluate $s^{(r)}$ on $\mathcal{D}_{\text{search}}$ and admit
it if $c(s^{(r)},x)<c(\mathcal{P}^{(r-1)},x)$ for at least one
instance $x$; otherwise, the portfolio remains unchanged.
This yields $\mathcal{P}^{(r)}$.
In either case, the history $\mathcal{H}^{(r)}$ is updated
to inform the next iteration.
Initialization uses the same admission rule.
After all iterations, redundant configurations are removed
sequentially without changing the per-instance best costs
on $\mathcal{D}_{\text{search}}$.

This framework leaves two key design questions:
\textbf{(Q1)} How can problem structure and solver parameter
semantics guide the generation of initial configurations
with complementary potential?
\textbf{(Q2)} How can portfolio performance and search history
guide adaptation of the working subspace within the fixed base
configuration space to discover complementary configurations
more effectively?

%% file: Methodology_Discovery.tex
\begin{figure*}[t]
    \centering
    \includegraphics[width=0.9\linewidth]{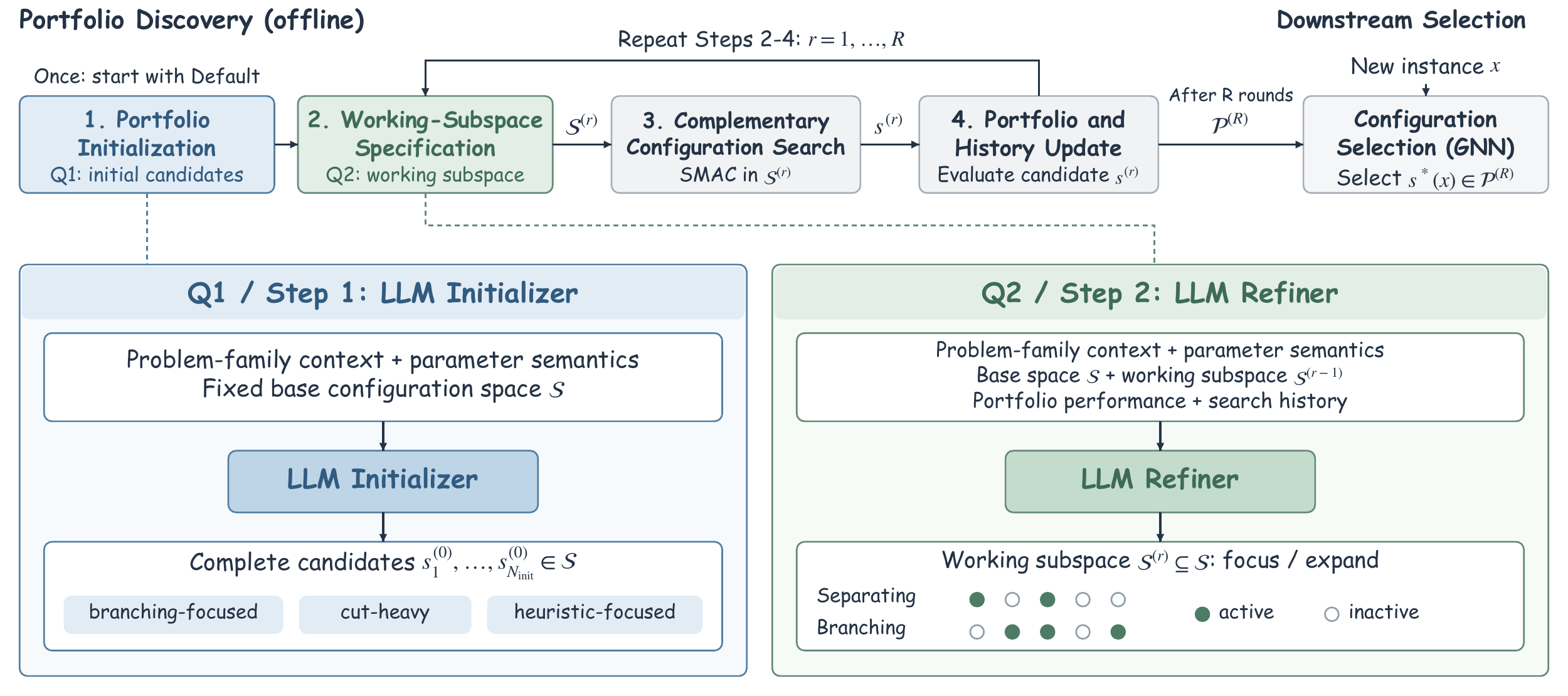}
    \caption{Overview of LEAP.
The Initializer proposes candidates for Step~1, while the Refiner
adapts the working subspace within the fixed base configuration space
$\mathcal{S}$ in Step~2 for subsequent SMAC search.
Dashed links indicate expanded views of these two interfaces.}
    \label{fig:workflow}
\end{figure*}

LEAP combines problem-family knowledge and the semantics of solver
parameters with empirical feedback to guide configuration portfolio
discovery. As illustrated in Figure~\ref{fig:workflow}, LEAP addresses
the two design questions posed in Section~\ref{Section:Problem}
using an LLM Initializer and an LLM Refiner. The Initializer proposes
initial configurations with different strategic emphases. The Refiner
uses portfolio performance and search history to adapt the working
subspace within the fixed base configuration space; an algorithm
configurator then searches this subspace for complementary
configurations. We describe these two mechanisms below, followed by
the downstream deployment of the discovered portfolio. The complete
discovery algorithm is provided in
Appendix~\ref{Appendix:Algorithm}.

\subsection{Configuration Portfolio Initialization}
\label{sec:portfolio-initialization}

The Initializer constructs a diverse set of candidate configurations rather than committing to a single configuration shared by all instances. Its prompt contains three types of information.

\par\noindent\textbf{Problem-family context.}
The prompt provides a natural-language description of the problem
family, its MILP formulation, and its salient structural
characteristics. It also identifies which data components vary
across instances. This information contextualizes the configuration
proposals without assuming that a particular structural property
necessarily favors a specific parameter setting.

\par\noindent\textbf{Parameter semantics and configuration space.}
We describe each parameter's function and trade-offs and enumerate
its base admissible set $\mathcal{S}_i$. To instantiate a proposed
strategy, the LLM selects one admissible value for every tunable
parameter from its corresponding set $\mathcal{S}_i$. The resulting
combination forms a complete configuration
$s \in \mathcal{S}$.

\par\noindent\textbf{Output requirements.}
The LLM is instructed to propose $N_{\mathrm{init}}$ complete
configurations. Each configuration must assign an admissible value
to every tunable parameter and be accompanied by a brief description
of its intended strategy and rationale. The candidates are requested
to represent distinct strategic emphases, such as aggressive cut
generation, primal-heuristic search, branching-focused search, or
conservative overhead control.

The resulting candidates
$s_1^{(0)},\ldots,s_{N_{\mathrm{init}}}^{(0)}$
are first checked for completeness and admissibility. They are then
evaluated sequentially on $\mathcal{D}_{\mathrm{search}}$ and admitted
according to the portfolio-update rule in
Section~\ref{Section:Problem}, yielding the initial portfolio
$\mathcal{P}^{(0)}$ and evaluation history $\mathcal{H}^{(0)}$.
The accompanying rationales describe the intended strategies, whereas
admission depends only on measured solver performance. The box below
presents a condensed excerpt from a recorded initialization prompt and
response; complete initialization and refinement examples are provided
in Appendix~\ref{Appendix:LLM Prompt Example}.

\noindent\fbox{%
\parbox{\dimexpr\linewidth-2\fboxsep-2\fboxrule\relax}{%
\textit{\textbf{Example Prompt \& Response Snippet (Initialization):}}\\
\textbf{Prompt Context:}
``...Load balancing with binary job assignments, capacity constraints, and a dense assignment structure. Propose 10 diverse SCIP configurations...''\\[2pt]
\textbf{LLM Response:}
\textcolor{blue}{\textbf{Strategy 3:}}
\texttt{branching-focused}\\
\textcolor{teal}{\textbf{Params:}}
\texttt{branching/scorefunc=q,}\\
\texttt{separating/clique/freq=10, heuristics/rins/freq=10, ...}\\
\textcolor{purple}{\textbf{Rationale:}}
Optimize branching decisions for the dense assignment matrix.\\
\textcolor{blue}{\textbf{Other strategies:}}
\texttt{cut-heavy, heuristic-focused, ...}
}%
}
%This branching-oriented candidate retains cut separation and primal heuristics. The displayed parameters are an excerpt from one complete configuration.

\subsection{Adaptive Working-Subspace Refinement}

As the portfolio develops, subsequent search seeks configurations
that improve its existing coverage. LEAP therefore adapts the working
subspace using accumulated feedback. At round $r$, the working
subspace is
$\mathcal{S}^{(r)}=\prod_{i=1}^{M}\mathcal{S}_i^{(r)}$, where
$\varnothing\neq\mathcal{S}_i^{(r)}\subseteq\mathcal{S}_i$.
The base configuration space $\mathcal{S}$ remains fixed, while
refinement changes which admissible values are available to the
configurator. Each refinement prompt contains three elements.

\par\noindent\textbf{Problem and search-space context.}
The prompt includes the problem description and parameter semantics
and provides, for each parameter $i$, its base admissible set
$\mathcal{S}_i$, current working set
$\mathcal{S}_i^{(r-1)}$, and previous refinement actions.

\par\noindent\textbf{Portfolio and search feedback.}
The LLM receives the current portfolio $\mathcal{P}^{(r-1)}$,
history $\mathcal{H}^{(r-1)}$, and recent search statistics,
including observed configurations, their performance relative to
the portfolio, and parameter-value summaries. These observations
inform exploration but are not treated as causal estimates of
individual parameter effects.

\par\noindent\textbf{Output requirements.}
For each proposed change to parameter $i$, the LLM must specify an
operation, an updated working set $\mathcal{S}_i^{(r)}$, and a
rationale for the change. A \texttt{focus} action replaces the
current working set with a nonempty strict subset, whereas an
\texttt{expand} action retains the current values and restores
additional values from the base admissible set $\mathcal{S}_i$.
Parameters not targeted by an action remain unchanged.

\noindent\fbox{%
\parbox{\dimexpr\linewidth-2\fboxsep-2\fboxrule\relax}{%
\textit{\textbf{Example Prompt \& Response Snippet (Refinement):}}\\
\textbf{Prompt Context:}
``...Current \texttt{mcf/freq} values: $\{0,5\}$;
mean relative costs for both are near $1$.
Base choices: $\{-1,0,1,5,10,20\}$.
Propose a working-subspace update...''\\[2pt]
\textbf{LLM Response:}
\textcolor{blue}{\textbf{Operation:}}
\texttt{expand}\\
\textcolor{teal}{\textbf{Update:}}
\texttt{mcf/freq}: $\{0,5\}\rightarrow\{-1,0,5,10\}$\\
\textcolor{purple}{\textbf{Rationale:}}
Weak, mixed gains motivate broader exploration within the base space.
}%
}

The proposed actions are validated for parameter names,
admissibility, nonempty value sets, and the required subset or
superset relationships. Invalid outputs leave the current working
subspace unchanged.

An algorithm configurator, instantiated as SMAC in this work,
then searches $\mathcal{S}^{(r)}$ using the portfolio-aware
objective defined in Section~\ref{Section:Problem}.
Solver evaluations of the returned candidate update
$\mathcal{P}^{(r)}$ and $\mathcal{H}^{(r)}$, providing feedback
for the next refinement round.

\subsection{Downstream Configuration Selection}

To use the discovered portfolio on unseen instances, we train
a GNN-based configuration selector.
MILP instances are represented as variable--constraint bipartite
graphs~\citep{gasse2019exact}, using the same feature set as
BenLOC~\citep{li2025benloc}.
For a final portfolio of size $K=|\mathcal{P}^{(R)}|$, the predictor
$f_\theta:\mathcal{X}\rightarrow\mathbb{R}^K$ outputs normalized
solving times relative to Default, with $f_\theta^{(k)}(x)$
corresponding to configuration $s_k$.

We construct normalized targets from precomputed solving times on
$\mathcal{D}_{\mathrm{train}}$ and train the predictor using
Smooth L1 loss.
Normalization, architecture, and training details are provided in
Appendix~\ref{Appendix:Experiment Setups:GNN Selector}.
For an unseen instance $x$, the selector chooses
$s^*(x)=\arg\min_{s_k\in\mathcal{P}^{(R)}}f_\theta^{(k)}(x)$,
the configuration with the lowest predicted value.

%% file: Experiment.tex
% Complete experiment section: prose, four tables, and two figure environments.
% Paste this file as the experiment section; keep the figure/ PDFs and bibliography.
% Standard packages used: graphicx, booktabs, amsmath, wrapfig, caption (or subcaption).
% All experiment-specific formatting commands are defined here; no extra .tex files are needed.
% Shared names and caption settings. Main tables retain the user's original layout.
\providecommand{\leaptablefont}{\fontsize{8}{9.2}\selectfont}
\providecommand{\leapcell}[2]{\shortstack[r]{#1\\#2}}
\providecommand{\leaphead}[2]{\shortstack[c]{#1\\#2}}
\providecommand{\leapdata}[1]{\texttt{#1}}
\providecommand{\leapNoBoth}{LEAP w/o Init \& Refine}
\providecommand{\leapNoRefine}{LEAP w/o Refine}
\providecommand{\leapNoInit}{LEAP w/o Init}
\captionsetup[table]{font=small,skip=4pt}
\captionsetup[figure]{font=small,skip=4pt}

In this section, we evaluate LEAP against default solver configurations and representative baselines. Our experiments address the following research questions:
(\textbf{RQ1}) \emph{Overall performance.} How does LEAP perform relative to the default SCIP and Gurobi configurations and representative baselines?
(\textbf{RQ2}) \emph{Effectiveness of LLM-empowered portfolio discovery.} How do portfolio initialization and working-subspace refinement contribute to the quality of the discovered portfolios?
(\textbf{RQ3}) \emph{Cross-scale generalization.} How well do the discovered portfolios and trained selectors transfer, without adaptation, across planning horizons and problem scales?
(\textbf{RQ4}) \emph{Scaling with the discovery budget.} How does solving performance scale with the discovery budget?

\paragraph{Benchmarks and Experiment Setup.}
We evaluate LEAP on 12 diverse datasets from the Re-optimization~\citep{bolusani2024mip} and BenLOC~\citep{li2025benloc} benchmarks. The 10 Re-optimization datasets are categorized into \emph{easy} (single varying component) and \emph{hard} (multiple components, large scale). To assess structural diversity, we include \texttt{load\_balancing} (\texttt{load}) and \texttt{nn\_verification} (\texttt{nn}) from BenLOC. All experiments use SCIP 9.0.2 and Gurobi 12.0.3 with three random seeds. We enforce a 10-hour total SMAC search budget for all search-based methods. Portfolio-based approaches use $r=5$ iterations, with 2 hours of search per iteration using SMAC~\citep{lindauer2022smac3} as the algorithm configurator; variants with LLM-based initialization use $|\mathcal{P}_0|=10$. Discovery and selector training are offline; online selection requires no LLM calls or configuration search. For example, on SCIP \texttt{load}, selection including graph
construction takes 0.24\,s per instance versus 217.7\,s for solving
(Appendix~\ref{app:offline-cost}). Detailed descriptions of experiment setup and benchmarks can be found in Appendix~\ref{Appendix:Experiment Setups:Configuration Search} and Appendix~\ref{Appendix:Benchmarks}, respectively.

\paragraph{Evaluation Metrics.}
Following our formulation, we measure the performance cost
$c(s,x)$ as solving time.
Let $\mathcal{D}_{\text{test}}$ denote the test set of $N$ instances.
Our primary metric is the \emph{average solving time}:
$T=\frac{1}{N}\sum_{x\in\mathcal{D}_{\text{test}}}t(x)$,
where $t(x)$ is the time taken to solve instance $x$.
We report the improvement over the default solver,
$\text{Imp.}=\frac{T_{\text{def}}-T}{T_{\text{def}}}\times100\%$,
where $T_{\text{def}}$ is its average solving time.
Since performance depends on both portfolio quality and configuration
selection, we also report \emph{per-instance best (PI)} performance
to assess portfolio quality independently of the selector.
PI assumes a hypothetical perfect selector that always chooses
the best configuration from the portfolio for each instance.
Instances are solved to optimality, except for \texttt{load},
which uses a relative optimality gap of $0.05$,
with unsolved instances assigned the 500-second time limit.

\paragraph{Baselines.}
To evaluate overall performance, we compare \textbf{LEAP} against:
(i) \textbf{Default}: SCIP and Gurobi with their respective default
configurations.
(ii) \textbf{DGCAC}: A state-of-the-art instance-specific method
that clusters instances using unsupervised GNN embeddings~\citep{song2023instance},
representing a clustering-based approach to configuration portfolio construction.
(iii) \textbf{LLM-Cold-Start}, which uses the configurations from
the LLM initializer without SMAC optimization~\citep{lawless2025llms},
selects the best of $|\mathcal{P}_0|=10$ configurations on the validation set,
and applies that single configuration to all test instances,
evaluating LLM-generated configurations without subsequent numerical search.
(iv) \textbf{Global-SMAC}, which uses the full 10-hour SMAC search budget
to find a single configuration with the best average performance
on $\mathcal{D}_{\text{search}}$.
We also conduct three ablations to isolate the gains of each component of LEAP:
(a) \textbf{LEAP w/o Init \& Refine} (w/o Both), which performs standard
iterative portfolio discovery from Default without either LLM-based
initialization or refinement, following Hydra~\citep{xu2011hydra};
(b) \textbf{LEAP w/o Refine}, which employs LLM-based initialization
but performs standard iterative portfolio discovery without the
LLM Refiner; and
(c) \textbf{LEAP w/o Init}, which starts from Default and retains
the LLM Refiner.
LEAP and its three ablations use the same GNN-based selection protocol.
Further details regarding the baselines can be found in
Appendix~\ref{Appendix:Experiment Setups:Baselines}.

\subsection{Experiment Results}

% ----- RQ1: SCIP -----
\begin{table*}[!t]
\centering
\caption{\textbf{(RQ1)} SCIP results: mean solving time (s) and improvement over Default (Imp., \%). Both denotes Init and Refine. Cold-Start refers to LLM-cold-start.}
\label{tab:rq1-scip-10h}
{\fontsize{7.5}{8}\selectfont
\setlength{\tabcolsep}{1.5pt}
\renewcommand{\arraystretch}{1.0}
\setlength{\aboverulesep}{0.2ex}
\setlength{\belowrulesep}{0.3ex}
\setlength{\cmidrulesep}{0pt}
\renewcommand{\arraystretch}{1.05}
\begin{tabular*}{\textwidth}{@{\extracolsep{\fill}}l c cc cc cc | cc cc cc cc@{}}
\toprule
& Default
& \multicolumn{2}{c}{DGCAC}
& \multicolumn{2}{c}{Global-SMAC}
& \multicolumn{2}{c}{Cold-Start}
& \multicolumn{2}{c}{w/o Both}
& \multicolumn{2}{c}{w/o Refine}
& \multicolumn{2}{c}{w/o Init}
& \multicolumn{2}{c}{LEAP} \\
\cmidrule(lr){2-2}
\cmidrule(lr){3-4}
\cmidrule(lr){5-6}
\cmidrule(lr){7-8}
\cmidrule(lr){9-10}
\cmidrule(lr){11-12}
\cmidrule(lr){13-14}
\cmidrule(lr){15-16}
Dataset & Time $\downarrow$
& Time $\downarrow$ & Imp. $\uparrow$
& Time $\downarrow$ & Imp. $\uparrow$
& Time $\downarrow$ & Imp. $\uparrow$
& Time $\downarrow$ & Imp. $\uparrow$
& Time $\downarrow$ & Imp. $\uparrow$
& Time $\downarrow$ & Imp. $\uparrow$
& Time $\downarrow$ & Imp. $\uparrow$ \\
\midrule
\multicolumn{16}{c}{\textit{Easy datasets}} \\
\midrule
\texttt{bnd\_2} & 248.7
& 259.9 & -4.5 & 201.5 & 19.0 & 270.4 & -8.7
& 212.9 & 14.4 & 218.1 & 12.3 & 228.0 & 8.3
& \textbf{195.6} & \textbf{21.4} \\
\texttt{bnd\_3} & 420.2
& 408.1 & 2.9 & \textbf{379.9} & \textbf{9.6} & 408.6 & 2.8
& 390.9 & 7.0 & 383.2 & 8.8 & 403.1 & 4.1
& 394.3 & 6.2 \\
\texttt{rhs\_2} & 92.1
& 61.7 & 33.0 & 66.9 & 27.4 & 54.3 & 41.0
& 60.6 & 34.2 & 53.3 & 42.1 & 60.4 & 34.4
& \textbf{52.2} & \textbf{43.2} \\
\texttt{rhs\_4} & 89.5
& 84.0 & 6.1 & 67.5 & 24.6 & 99.1 & -10.7
& 65.1 & 27.3 & 62.9 & 29.7 & 62.8 & 29.8
& \textbf{59.5} & \textbf{33.6} \\
\texttt{obj\_1} & 465.8
& 436.6 & 6.3 & 415.7 & 10.8 & 463.7 & 0.5
& 412.1 & 11.5 & 414.4 & 11.0 & \textbf{392.1} & \textbf{15.8}
& 399.6 & 14.2 \\
\midrule
\multicolumn{16}{c}{\textit{Hard datasets}} \\
\midrule
\texttt{rhs\_3} & 325.4
& 327.1 & -0.5 & 317.4 & 2.5 & 299.5 & 8.0
& 313.1 & 3.8 & 297.4 & 8.6 & 321.7 & 1.1
& \textbf{290.7} & \textbf{10.7} \\
\texttt{obj\_2} & 392.3
& 398.4 & -1.6 & 364.5 & 7.1 & 394.8 & -0.6
& 383.7 & 2.2 & 365.5 & 6.8 & 387.0 & 1.4
& \textbf{364.3} & \textbf{7.1} \\
\texttt{mix\_1} & 191.0
& 154.2 & 19.3 & 146.3 & 23.4 & 125.9 & 34.1
& 155.7 & 18.5 & 150.9 & 21.0 & 156.3 & 18.2
& \textbf{125.3} & \textbf{34.3} \\
\texttt{mix\_2} & 285.7
& 264.0 & 7.6 & \textbf{259.2} & \textbf{9.3} & 273.9 & 4.1
& 285.8 & 0.0 & 268.1 & 6.2 & 297.5 & -4.1
& 264.4 & 7.5 \\
\texttt{mix\_3} & 98.0
& 91.4 & 6.7 & 95.3 & 2.8 & 134.5 & -37.2
& 111.8 & -14.1 & 98.8 & -0.8 & 99.6 & -1.6
& \textbf{86.0} & \textbf{12.1} \\
\midrule
\multicolumn{16}{c}{\textit{BenLOC datasets}} \\
\midrule
\texttt{nn} & 77.4
& 65.6 & 15.2 & 72.3 & 6.6 & 81.9 & -5.8
& 58.9 & 23.9 & 55.8 & 27.9 & 60.5 & 21.8
& \textbf{52.9} & \textbf{31.8} \\
\texttt{load} & 250.7
& 348.6 & -39.1 & 241.9 & 3.5 & 243.9 & 2.7
& 252.3 & -0.6 & 241.1 & 3.8 & 235.5 & 6.1
& \textbf{217.7} & \textbf{13.2} \\
\bottomrule
\end{tabular*}
}
\end{table*}

% ----- RQ1: Gurobi -----
\begin{table*}[!t]
\centering
\caption{\textbf{(RQ1)} Gurobi results: mean solving time (s) and improvement over Default (Imp., \%). Both denotes Init and Refine. Cold-Start refers to LLM-cold-start.}
\label{tab:rq1-gurobi-10h}
{\fontsize{7.5}{8}\selectfont
\setlength{\tabcolsep}{1.5pt}
\renewcommand{\arraystretch}{1.0}
\setlength{\aboverulesep}{0.2ex}
\setlength{\belowrulesep}{0.3ex}
\setlength{\cmidrulesep}{0pt}
\renewcommand{\arraystretch}{1.05}
\begin{tabular*}{\textwidth}{@{\extracolsep{\fill}}l c cc cc cc | cc cc cc cc@{}}
\toprule
& Default
& \multicolumn{2}{c}{DGCAC}
& \multicolumn{2}{c}{Global-SMAC}
& \multicolumn{2}{c}{Cold-Start}
& \multicolumn{2}{c}{w/o Both}
& \multicolumn{2}{c}{w/o Refine}
& \multicolumn{2}{c}{w/o Init}
& \multicolumn{2}{c}{LEAP} \\
\cmidrule(lr){2-2}
\cmidrule(lr){3-4}
\cmidrule(lr){5-6}
\cmidrule(lr){7-8}
\cmidrule(lr){9-10}
\cmidrule(lr){11-12}
\cmidrule(lr){13-14}
\cmidrule(lr){15-16}
Dataset & Time $\downarrow$
& Time $\downarrow$ & Imp. $\uparrow$
& Time $\downarrow$ & Imp. $\uparrow$
& Time $\downarrow$ & Imp. $\uparrow$
& Time $\downarrow$ & Imp. $\uparrow$
& Time $\downarrow$ & Imp. $\uparrow$
& Time $\downarrow$ & Imp. $\uparrow$
& Time $\downarrow$ & Imp. $\uparrow$ \\
\midrule
\multicolumn{16}{c}{\textit{Easy datasets}} \\
\midrule
\texttt{bnd\_2} & 271.5
& 251.8 & 7.3 & \textbf{249.6} & \textbf{8.1} & 282.8 & -4.2
& 270.2 & 0.5 & 271.5 & 0.0 & 274.3 & -1.0
& 269.3 & 0.8 \\
\texttt{bnd\_3} & 277.0
& 273.8 & 1.2 & 263.1 & 5.0 & 273.3 & 1.3
& 278.4 & -0.5 & 261.2 & 5.7 & 277.3 & -0.1
& \textbf{258.5} & \textbf{6.7} \\
\texttt{rhs\_2} & 14.2
& 10.3 & 27.5 & 11.1 & 21.8 & 7.5 & 47.2
& 6.6 & 53.5 & 6.4 & 54.9 & 6.2 & 56.3
& \textbf{6.1} & \textbf{57.2} \\
\texttt{rhs\_4} & 15.1
& 9.7 & 35.8 & 12.6 & 16.6 & 7.5 & 50.3
& 6.2 & 58.9 & 6.0 & 60.3 & 6.2 & 58.9
& \textbf{5.2} & \textbf{65.5} \\
\texttt{obj\_1} & 109.4
& \textbf{98.9} & \textbf{9.6} & 105.3 & 3.7 & 99.0 & 9.5
& 109.2 & 0.2 & 108.2 & 1.1 & 114.7 & -4.8
& 103.7 & 5.2 \\
\midrule
\multicolumn{16}{c}{\textit{Hard datasets}} \\
\midrule
\texttt{rhs\_3} & 23.7
& 23.0 & 3.0 & 25.8 & -8.9 & 23.5 & 0.8
& 25.1 & -5.9 & 34.8 & -46.8 & 31.5 & -32.9
& \textbf{22.9} & \textbf{3.7} \\
\texttt{obj\_2} & 27.7
& 28.3 & -2.2 & 25.7 & 7.2 & 13.1 & 52.7
& 4.1 & 85.2 & 5.3 & 80.9 & \textbf{1.2} & \textbf{95.7}
& 1.5 & 94.5 \\
\texttt{mix\_1} & 12.6
& 13.6 & -7.9 & 12.2 & 3.2 & 13.4 & -6.3
& 12.3 & 2.4 & 13.4 & -6.3 & 12.6 & 0.0
& \textbf{12.0} & \textbf{4.2} \\
\texttt{mix\_2} & 59.0
& 47.8 & 19.0 & 45.7 & 22.5 & 23.3 & 60.5
& 26.6 & 54.9 & 24.7 & 58.1 & 40.4 & 31.5
& \textbf{22.5} & \textbf{62.1} \\
\texttt{mix\_3} & 9.5
& 8.8 & 7.4 & 8.6 & 9.5 & 11.7 & -23.2
& 13.1 & -37.9 & 7.7 & 18.9 & 15.0 & -57.9
& \textbf{6.6} & \textbf{30.1} \\
\midrule
\multicolumn{16}{c}{\textit{BenLOC datasets}} \\
\midrule
\texttt{nn} & 6.2
& 5.1 & 17.7 & 5.2 & 16.1 & 5.6 & 9.7
& 5.1 & 17.7 & 4.9 & 21.0 & 5.9 & 4.8
& \textbf{4.6} & \textbf{26.0} \\
\texttt{load} & 14.9
& 3.5 & 76.5 & 1.3 & 91.3 & 2.1 & 85.9
& 0.9 & 94.0 & 0.8 & 94.6 & 0.9 & 94.0
& \textbf{0.8} & \textbf{94.7} \\
\bottomrule
\end{tabular*}
}
\end{table*}

\paragraph{(RQ1) Overall performance.}
\textbf{LEAP improves solving performance across both solvers.}
Tables~\ref{tab:rq1-scip-10h} and~\ref{tab:rq1-gurobi-10h} show that LEAP achieves the lowest mean solving time on 9 of 12 benchmarks for SCIP and Gurobi, respectively, and outperforms Default on all 24 solver--benchmark pairs. Improvements over Default reach 43.2\% on SCIP \texttt{rhs\_2} and 94.7\% on Gurobi \texttt{load}. LEAP also outperforms DGCAC on 21 of the 24 solver--benchmark pairs, demonstrating gains not only over solver defaults but also over an existing instance-specific configuration method. These results span different solvers, problem structures, and forms of instance variation, showing that LEAP-discovered portfolios translate into broad practical solving-time gains through downstream selection. The evaluated benchmarks include challenging settings where Default solves only 39.7--84.0\% of test instances within 500 seconds. LEAP improves solve rates on all seven such SCIP benchmarks (Appendix~\ref{app:solve-rates}).

\textbf{Complementary-configuration search builds on effective LLM-generated starting configurations.}
By selecting just one of ten LLM-proposed candidates on the validation set, LLM-Cold-Start improves over Default by 47.2\% on Gurobi \texttt{rhs\_2} and 60.5\% on \texttt{mix\_2}. These results support the value of problem descriptions and solver parameter semantics for initialization.
However, generating candidates and selecting a single configuration does not fully exploit their different strengths across instances. By combining these suggestions with numerical search for complementary configurations, LEAP outperforms LLM-Cold-Start on 23 of 24 solver--benchmark pairs, reducing solving time from 99.1 to 59.5 seconds on SCIP \texttt{rhs\_4} and from 13.1 to 1.5 seconds
on Gurobi \texttt{obj\_2}. LLM-Cold-Start slightly outperforms LEAP on Gurobi \texttt{obj\_1}, showing that effective initial configurations can also support competitive static deployment on some benchmarks. Since this comparison involves differences in both subsequent discovery and deployment, RQ2 further examines the contributions of the two LLM components to portfolio quality.

\textbf{LEAP outperforms unguided portfolio search and Global-SMAC overall.}
Full LEAP achieves lower mean solving times than \leapNoBoth{} on 11 of 12 SCIP benchmarks and all 12 Gurobi benchmarks. LEAP and \leapNoBoth{} share the same portfolio-update mechanism, 10-hour SMAC search budget, and downstream GNN training protocol, supporting the combined value of LLM initialization and refinement for portfolio discovery.
Global-SMAC devotes the entire 10-hour search budget to optimizing a single configuration, whereas LEAP distributes the same search budget across iterative searches for complementary configurations.
Under this equal search budget, LEAP outperforms Global-SMAC on 21 of 24 solver--benchmark pairs, reducing solving time from 25.7 to 1.5 seconds on Gurobi \texttt{obj\_2} and from 12.6 to
5.2 seconds on \texttt{rhs\_4}. These results show that discovering and selecting among complementary
configurations can be more effective than concentrating the search budget on a single global configuration.

% ----- rq2_figures: inline table/figure code -----
\begin{figure}[!t]
\centering
\begin{minipage}[t]{0.47\linewidth}
\centering
\includegraphics[width=\linewidth]{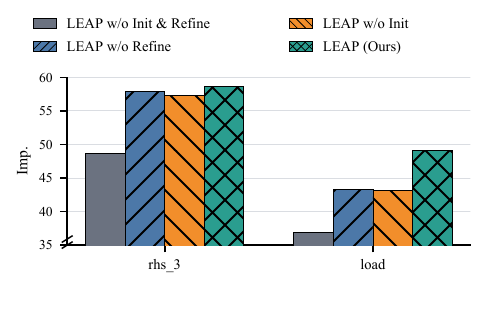}
\vspace{-0.5cm}
\caption{\textbf{RQ2: Final portfolio quality.} PI improvement over Default on SCIP $\mathcal{D}_{\mathrm{search}}$ after five discovery iterations. Higher is better.}
\label{fig:rq2-oracle}
\end{minipage}\hfill
\begin{minipage}[t]{0.47\linewidth}
\centering
\includegraphics[width=\linewidth]{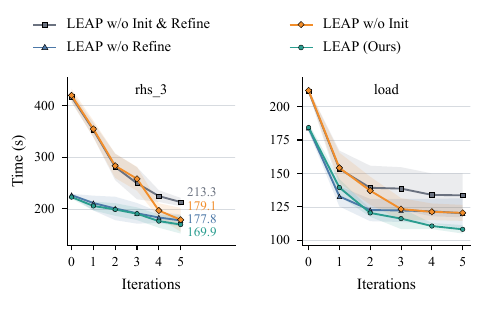}
\vspace{-0.5cm}
\caption{\textbf{RQ2: Discovery trajectories.} Mean PI solving time on SCIP $\mathcal{D}_{\mathrm{search}}$ across discovery iterations. Lower is better.}
\label{fig:rq2-trajectories}
\end{minipage}
\end{figure}
% ----- end rq2_figures -----

\paragraph{(RQ2) Effectiveness of LLM-empowered portfolio discovery.}
\textbf{Combining both LLM roles yields the best portfolios on both benchmarks.}
Figure~\ref{fig:rq2-oracle} compares the final PI performance of the four discovery variants on SCIP \texttt{rhs\_3} and
\texttt{load}, directly assessing the quality of the discovered portfolios on $\mathcal{D}_{\mathrm{search}}$. On \texttt{rhs\_3}, final PI costs are 213.3, 177.8, 179.1, and 169.9 seconds for \leapNoBoth{}, \leapNoRefine{}, \leapNoInit{}, and full LEAP, respectively; \texttt{load} shows the same relative ordering. Each component improves portfolio quality individually, while combining them yields further gains.

\textbf{The initializer provides a stronger starting portfolio.}
In Figure~\ref{fig:rq2-trajectories}, \leapNoRefine{} and full LEAP already outperform the default-initialized variants at iteration zero. By using problem descriptions and parameter
semantics to propose candidates, the Initializer gives discovery a stronger starting portfolio, reducing its reliance on budget-limited numerical search for initial improvements.

\textbf{The refiner improves portfolios beyond initialization alone.}
Under the same number of iterations and SMAC search budget,
full LEAP achieves lower final PI costs than \leapNoRefine{}
on both benchmarks.
Without the initializer, \leapNoInit{} also outperforms
\leapNoBoth{}, showing that refinement benefits are not limited
to LLM-initialized portfolios.
Figure~\ref{fig:rq2-trajectories} further shows gains in later
iterations, particularly on \texttt{load}, where full LEAP
continues to improve as gains without refinement become smaller.
By adapting the working subspace using portfolio performance
and search feedback, the Refiner guides where SMAC searches
for further complementary configurations.
Test-set PI comparisons across all 12 benchmarks and both
solvers are reported in Appendix~\ref{app:test-portfolio-quality}.

\paragraph{(RQ3) Cross-scale generalization.}
We examine generalization in two respects: whether discovered portfolios remain effective on larger instances, and whether trained selectors can exploit these portfolios. We therefore transfer the portfolios and GNNs obtained on the six-week \texttt{mix\_2} benchmark with Gurobi to 13- and 21-week instances, reporting PI and GNN performance separately. Detailed settings are provided in Appendix~\ref{app:cross-scale-generalization}.

% ----- rq3_wrap: inline wrapped table -----
\begin{wraptable}{r}{0.48\textwidth}
\vspace{-8pt}
\centering
\caption{\textbf{RQ3: Cross-scale generalization.} Gurobi time (s), std. dev. below.}
\label{tab:sap-generalization}
{\fontsize{7.5}{8}\selectfont
\setlength{\tabcolsep}{1.5pt}
\renewcommand{\arraystretch}{0.9}
\begin{tabular*}{\linewidth}{@{\extracolsep{\fill}}lrrr@{}}
\toprule
Method & Default & PI & GNN \\
\midrule
\multicolumn{4}{c}{\textit{13 weeks}} \\
\midrule
\shortstack[l]{LEAP\\\phantom{(0.0)}} & \leapcell{181.6}{(4.8)} & \leapcell{\textbf{134.2}}{(3.2)} & \leapcell{\textbf{168.7}}{(29.1)} \\[2pt]
\shortstack[l]{w/o Init \& Refine\\\phantom{(0.0)}} & \leapcell{181.4}{(6.0)} & \leapcell{178.9}{(4.7)} & \leapcell{262.4}{(22.7)} \\
\midrule
\multicolumn{4}{c}{\textit{21 weeks}} \\
\midrule
\shortstack[l]{LEAP\\\phantom{(0.0)}} & \leapcell{376.8}{(5.6)} & \leapcell{\textbf{310.2}}{(17.0)} & \leapcell{\textbf{356.4}}{(21.8)} \\[2pt]
\shortstack[l]{w/o Init \& Refine\\\phantom{(0.0)}} & \leapcell{379.5}{(4.6)} & \leapcell{379.5}{(4.4)} & \leapcell{440.3}{(26.7)} \\
\bottomrule
\end{tabular*}
}
\vspace{-8pt}
\end{wraptable}
% ----- end rq3_wrap -----
\textbf{LEAP transfers to larger instances at both the portfolio and selector levels.}
As shown in Table~\ref{tab:sap-generalization}, LEAP's PI solving times are 26.1\% and 17.7\% below Default on the 13- and 21-week groups, respectively, whereas the portfolios discovered by \leapNoBoth{} perform close to Default. These results show that the configurations discovered with LLM-guided initialization and refinement remain effective beyond the source problem distribution. Using the GNN selector obtained on the six-week \texttt{mix\_2} benchmark, LEAP also reduces solving time by 7.1\% and 5.4\%, without additional LLM calls, configuration search, or GNN training. Thus, the discovered portfolios can be deployed on larger instances with immediate solving-time benefits. The remaining gap between PI and GNN performance indicates that some portfolio gains are not fully realized, leaving downstream selection as a bottleneck to exploiting the available configurations.

\paragraph{(RQ4) Scaling with the discovery budget.}

\textbf{Additional discovery yields further performance gains.}\par
% ----- rq4_wrap: inline wrapped table -----
\begin{wraptable}{r}{0.46\textwidth}
\vspace{-8pt}
\centering
\caption{\textbf{RQ4: Discovery iterations.} SCIP time (s), improvement (\%) below. Each portfolio uses a separately trained GNN.}
\label{tab:iteration-results}
{\fontsize{9}{10.5}\selectfont
\setlength{\tabcolsep}{1.5pt}
\renewcommand{\arraystretch}{1.1}
\begin{tabular*}{\linewidth}{@{\extracolsep{\fill}}lrrrr@{}}
\toprule
Dataset & Default & \leaphead{5 iter.}{10\,h} & \leaphead{7 iter.}{14\,h} & \leaphead{9 iter.}{18\,h} \\
\midrule
\leapcell{\texttt{load}}{\phantom{0.0\%}} & \leapcell{250.7}{\phantom{0.0\%}} & \leapcell{217.7}{13.2\%} & \leapcell{202.1}{19.4\%} & \leapcell{\textbf{189.7}}{24.4\%} \\[5pt]
\leapcell{\texttt{rhs\_3}}{\phantom{0.0\%}} & \leapcell{325.4}{\phantom{0.0\%}} & \leapcell{290.6}{10.7\%} & \leapcell{280.9}{13.7\%} & \leapcell{\textbf{260.8}}{19.9\%} \\
\bottomrule
\end{tabular*}
}
\vspace{-8pt}
\end{wraptable}
% ----- end rq4_wrap -----
\noindent
We compare five, seven, and nine discovery iterations on SCIP \texttt{load} and \texttt{rhs\_3}, with two hours of SMAC search per iteration and a separately trained GNN for each portfolio (Appendix~\ref{app:iteration-protocol}). As shown in Table~\ref{tab:iteration-results}, improvements over Default increase from 13.2\% to 24.4\% on \texttt{load} and from 10.7\% to 19.9\% on \texttt{rhs\_3} when extending discovery from five to nine iterations. Gains continue beyond seven iterations: improvements rise from 19.4\% to 24.4\% on \texttt{load} and from 13.7\% to 19.9\% on \texttt{rhs\_3}. These results show that additional discovery can further improve downstream solving performance beyond the standard five-iteration budget.
\ifdefined\FloatBarrier\FloatBarrier\fi

%% file: Appendix.tex
\section{Experiment Setups}
\label{Appendix:Experiment Setups}

\subsection{Experiment Details of LLM-Guided Configuration Search}
\label{Appendix:Experiment Setups:Configuration Search}

Experiments use SCIP 9.0.2 and Gurobi 12.0.3 on a high-performance computing cluster equipped with Intel Xeon Platinum 8628 CPUs and NVIDIA A100 Tensor Core GPUs. The main experiments use three random seeds. The LLM components use \texttt{gpt-4o} through the OpenAI API.

The standard configuration-search budget is ten hours of SMAC per benchmark. LEAP first evaluates ten LLM-proposed candidates on $\mathcal{D}_{\mathrm{search}}$, retaining configurations with positive marginal contributions. It then performs five discovery iterations, each with two hours of serial SMAC search. After each iteration, the returned configuration is evaluated on all discovery instances outside the SMAC budget; cached costs for existing configurations are reused. The next search objective uses $\min(c(s,x),c(\mathcal{P},x))$, reflecting the updated portfolio. After construction, redundant configurations are removed if their removal leaves the per-instance portfolio costs unchanged. The final portfolio is then used for downstream selection.

\paragraph{Configuration search space.} Modern MILP solvers like SCIP expose thousands of tunable parameters. Many of these parameters, such as execution frequencies or iteration limits, have unbounded or extremely large integer domains (e.g., spanning from $-1$ to $\infty$). Direct optimization over this raw, quasi-continuous space is computationally intractable and highly inefficient for black-box configurators like SMAC. 

To ensure efficient exploration and meaningful LLM guidance, we carefully curate a bounded, discrete configuration space. For instance, SCIP frequency parameters typically follow a specific semantic structure: $-1$ disables the component, $0$ applies it only at the root node, and $n > 0$ applies it at every $n$-th depth level of the search tree. Accordingly, we discretize these unbounded ranges into a small set of representative categorical choices (e.g., $\{-1, 0, 1, 5, 10, 20\}$).

Furthermore, unlike many prior learning-based approaches that restrict their focus to a single solver component (e.g., only tuning separators or only tuning heuristics), we explicitly define a \emph{joint configuration space}. The fixed configuration spaces contain 25 SCIP parameters and 29 Gurobi parameters, listed in Tables~\ref{tab:scip-param-space-v4} and~\ref{tab:gurobi-param-space-v4}, respectively. The SCIP space spans four core solver components: 
\begin{itemize}
    \item \textbf{Separating:} Frequencies of various cutting plane generators (e.g., clique, implied bounds, Gomory).
    \item \textbf{Branching:} Variable selection strategies and pseudo-cost weighting factors.
    \item \textbf{Heuristics:} Execution frequencies of primal heuristics (e.g., RINS, ALNS) to discover early incumbents.
    \item \textbf{Presolving:} Limits on presolve rounds and early abort factors.
\end{itemize}
This parameter space allows our framework to discover complex synergies between different solver components, such as compensating for weak presolving with aggressive root-node cuts and intensive primal heuristics.

\begin{table*}[htbp]
  \centering
  {\fontsize{7.5}{9}\selectfont
  \setlength{\tabcolsep}{3pt}
  \caption{SCIP parameter space used in our experiments.}
  \label{tab:scip-param-space-v4}
  \label{tab:scip_param_space_summary}
  \begin{adjustbox}{width=\textwidth}
  \begin{tabular}{llp{5.0cm}l}
  \toprule
  Parameter & Meaning (brief) & Candidate values & Default \\
  \midrule
  \multicolumn{4}{c}{\textit{Separating (cut-generation frequency)}} \\
  \midrule
  \texttt{separating/aggregation/freq} & Aggregation separator frequency & \{-1, 0, 1, 5, 10, 20\} & 10 \\
  \texttt{separating/clique/freq} & Clique separator frequency & \{-1, 0, 1, 5, 10, 20\} & 0 \\
  \texttt{separating/mcf/freq} & Mixed-integer flow separator frequency & \{-1, 0, 1, 5, 10, 20\} & 0 \\
  \texttt{separating/impliedbounds/freq} & Implied-bound separator frequency & \{-1, 0, 1, 5, 10, 20\} & 10 \\
  \texttt{separating/cmir/freq} & CMIR separator frequency & \{-1, 0, 1, 5, 10, 20\} & 10 \\
  \texttt{separating/strongcg/freq} & Strong Chv\'atal--Gomory separator frequency & \{-1, 0, 1, 5, 10, 20\} & 10 \\
  \texttt{separating/zerohalf/freq} & Zero-half separator frequency & \{-1, 0, 1, 5, 10, 20\} & 10 \\
  \texttt{separating/gomory/freq} & Gomory separator frequency & \{-1, 0, 1, 5, 10, 20\} & 10 \\
  \texttt{separating/cgmip/freq} & CgMIP separator frequency & \{-1, 0, 1, 5, 10, 20\} & -1 \\
  \texttt{separating/oddcycle/freq} & Odd-cycle separator frequency & \{-1, 0, 1, 5, 10, 20\} & -1 \\
  \texttt{separating/rapidlearning/freq} & Rapid-learning call frequency & \{-1, 0, 1, 5, 10, 20\} & 5 \\
  \midrule
  \multicolumn{4}{c}{\textit{Branching}} \\
  \midrule
  \texttt{branching/scorefunc} & Branching score function & \{p, s, q\} & p \\
  \texttt{branching/scorefac} & Weight in branching-score computation & \{0.0, 0.167, 0.5, 0.75, 1.0\} & 0.167 \\
  \texttt{branching/preferbinary} & Whether to prefer binary variables & \{True, False\} & False \\
  \texttt{branching/lpgainnormalize} & LP-gain normalization scheme & \{d, l, s\} & s \\
  \texttt{branching/delaypscostupdate} & Whether to delay pseudo-cost updates & \{True, False\} & True \\
  \midrule
  \multicolumn{4}{c}{\textit{Primal heuristics (execution frequency)}} \\
  \midrule
  \texttt{heuristics/trivial/freq} & Trivial heuristic frequency & \{-1, 0, 1, 5, 10, 20\} & 0 \\
  \texttt{heuristics/rins/freq} & RINS heuristic frequency & \{-1, 0, 1, 5, 10, 15, 20, 25\} & 15 \\
  \texttt{heuristics/proximity/freq} & Proximity heuristic frequency & \{-1, 0, 1, 5, 10, 20\} & -1 \\
  \texttt{heuristics/pscostdiving/freq} & Pseudo-cost diving frequency & \{-1, 0, 1, 5, 10, 20\} & 10 \\
  \texttt{heuristics/randrounding/freq} & Randomized-rounding frequency & \{-1, 0, 1, 5, 10, 20\} & 10 \\
  \texttt{heuristics/alns/freq} & ALNS heuristic frequency & \{-1, 0, 1, 5, 10, 20\} & 20 \\
  \midrule
  \multicolumn{4}{c}{\textit{Presolving}} \\
  \midrule
  \texttt{presolving/maxrounds} & Maximum number of presolve rounds & \{-1, 0, 1, 5, 10, 20\} & -1 \\
  \texttt{presolving/maxrestarts} & Maximum number of presolve restarts & \{-1, 0, 1, 5, 10, 20\} & -1 \\
  \texttt{presolving/abortfac} & Factor controlling early presolve termination & \{0.0, 0.0008, 0.001, 0.01, 0.1\} & 0.0008 \\
  \bottomrule
  \end{tabular}
  \end{adjustbox}
  }
\end{table*}

\begin{table*}[htbp]
  \centering
  {\fontsize{7.5}{9}\selectfont
  \setlength{\tabcolsep}{3pt}
  \caption{Gurobi parameter space used in our experiments.}
  \label{tab:gurobi-param-space-v4}
  \begin{adjustbox}{width=\textwidth}
  \begin{tabular}{llp{5.3cm}l}
  \toprule
  Parameter & Meaning (brief) & Candidate values & Default \\
  \midrule
  \multicolumn{4}{c}{\textit{Cut generation}} \\
  \midrule
  \texttt{Cuts} & Global cut aggressiveness & \{-1, 0, 1, 2, 3\} & -1 \\
  \texttt{CliqueCuts} & Clique-cut generation level & \{-1, 0, 1, 2\} & -1 \\
  \texttt{CoverCuts} & Cover-cut generation level & \{-1, 0, 1, 2\} & -1 \\
  \texttt{FlowCoverCuts} & Flow-cover-cut generation level & \{-1, 0, 1, 2\} & -1 \\
  \texttt{MIRCuts} & MIR-cut generation level & \{-1, 0, 1, 2\} & -1 \\
  \texttt{StrongCGCuts} & Strong Chv\'atal--Gomory cut level & \{-1, 0, 1, 2\} & -1 \\
  \texttt{ZeroHalfCuts} & Zero-half-cut generation level & \{-1, 0, 1, 2\} & -1 \\
  \texttt{ImpliedCuts} & Implied-bound-cut generation level & \{-1, 0, 1, 2\} & -1 \\
  \texttt{InfProofCuts} & Infeasibility-proof-cut generation level & \{-1, 0, 1, 2\} & -1 \\
  \texttt{GomoryPasses} & Number of root Gomory-cut passes & \{-1, 0, 1, 2, 5, 10, 20\} & -1 \\
  \texttt{CutPasses} & Maximum number of cutting-plane passes & \{-1, 0, 1, 2, 5, 10, 20\} & -1 \\
  \midrule
  \multicolumn{4}{c}{\textit{Search focus and primal heuristics}} \\
  \midrule
  \texttt{MIPFocus} & Search emphasis (balanced, feasibility, optimality, or bound) & \{0, 1, 2, 3\} & 0 \\
  \texttt{Heuristics} & Fraction of effort devoted to primal heuristics & \{0.0, 0.01, 0.05, 0.1, 0.25, 0.5, 1.0\} & 0.05 \\
  \texttt{RINS} & RINS heuristic frequency in nodes & \{-1, 0, 1, 5, 10, 25, 50\} & -1 \\
  \texttt{PumpPasses} & Number of feasibility-pump passes & \{-1, 0, 1, 2, 5, 10, 20\} & -1 \\
  \texttt{MinRelNodes} & Node budget for the minimum-relaxation heuristic & \{-1, 0, 100, 500, 2000, 5000\} & -1 \\
  \texttt{ZeroObjNodes} & Node budget for the zero-objective heuristic & \{-1, 0, 100, 500, 2000, 5000\} & -1 \\
  \texttt{SubMIPNodes} & Node budget for sub-MIP heuristics & \{0, 50, 500, 2000\} & 500 \\
  \midrule
  \multicolumn{4}{c}{\textit{Branching and degeneracy handling}} \\
  \midrule
  \texttt{VarBranch} & Branching-variable selection strategy & \{-1, 0, 1, 2, 3\} & -1 \\
  \texttt{BranchDir} & Preferred branch direction & \{-1, 0, 1\} & 0 \\
  \texttt{DegenMoves} & Limit on degenerate simplex moves & \{-1, 0, 1, 5, 10, 20\} & -1 \\
  \midrule
  \multicolumn{4}{c}{\textit{Presolving}} \\
  \midrule
  \texttt{Presolve} & Presolve aggressiveness & \{-1, 0, 1, 2\} & -1 \\
  \texttt{PrePasses} & Maximum number of presolve passes & \{-1, 0, 1, 2, 5, 10, 20\} & -1 \\
  \texttt{Aggregate} & Presolve aggregation level & \{0, 1, 2\} & 1 \\
  \texttt{PreSparsify} & Presolve sparsification level & \{-1, 0, 1, 2\} & -1 \\
  \texttt{Symmetry} & Symmetry-detection level & \{-1, 0, 1, 2\} & -1 \\
  \midrule
  \multicolumn{4}{c}{\textit{LP and node relaxation}} \\
  \midrule
  \texttt{Method} & Root-relaxation solution method & \{-1, 0, 1, 2\} & -1 \\
  \texttt{NodeMethod} & Node-relaxation solution method & \{-1, 0, 1, 2\} & -1 \\
  \texttt{ScaleFlag} & Model-scaling strategy & \{-1, 0, 1, 2, 3\} & -1 \\
  \bottomrule
  \end{tabular}
  \end{adjustbox}
  }
\end{table*}

\subsection{Implementation Details of the GNN Selector}
\label{Appendix:Experiment Setups:GNN Selector}

\paragraph{Bipartite Graph Representation.}
Following the canonical representation for MILP instances introduced by~\cite{gasse2019exact} and BenLOC~\cite{li2025benloc}, we encode each problem instance as a heterogeneous bipartite graph $G=(\mathcal{V}_c,\mathcal{V}_v,\mathcal{E})$. Here, $\mathcal{V}_c$ represents the constraint nodes, $\mathcal{V}_v$ represents the variable nodes, and the edges $\mathcal{E}$ correspond to the non-zero coefficients in the constraint matrix. To facilitate bidirectional message passing, we model $\mathcal{E}$ as two directed relation types: constraint-to-variable and variable-to-constraint. The specific node and edge features utilized in our framework are summarized in Table~\ref{tab:gnn_features}.

\paragraph{Heterogeneous Graph Attention Network (HGAT).}
To capture the complex structural dependencies within the MILP instances, we adopt a Heterogeneous Graph Attention Network (GATv2)~\cite{brody2021attentive}, building upon the architectural designs of recent MIP learning frameworks (e.g., BenLOC). The model applies attention-based message passing across the bipartite relations. Let $h_i^{(c)}$ and $h_j^{(v)}$ denote the embeddings of constraint $i$ and variable $j$, respectively, and let $e_{ij}$ denote the edge feature (the scaled matrix coefficient) on link $(i,j)$. For a given attention head, the message from $j$ to $i$ is computed as:
\begin{equation}
    e_{j\to i} \;=\; \mathrm{LeakyReLU}\!\left(
        \mathbf{a}^{\top}\!\left(
            \Theta_s\, h_j^{(s)} + \Theta_t\, h_i^{(t)} + \Theta_e\, e_{ji}
        \right)\right),
    \qquad
    \alpha_{j\to i} \;=\; \frac{\exp(e_{j\to i})}{\sum_{k\in \mathcal{N}(i)} \exp(e_{k\to i})},
\end{equation}
where $(s,t)$ corresponds to either $(c,v)$ or $(v,c)$ depending on the message direction, $\mathcal{N}(i)$ denotes the neighborhood of node $i$, and $\Theta_\cdot, \mathbf{a}$ are learnable weight matrices. 

Multiple attention heads are concatenated to produce a hidden dimension $d_h$. After each HGAT block, we apply GraphNorm and a residual connection with a LeakyReLU activation. The initial raw node features are projected to dimension $d_h$ using a Fourier feature encoder and a linear layer. After $L$ message-passing blocks, we apply global sum pooling separately over the variable nodes and the constraint nodes. These pooled representations are concatenated and passed through a Multi-Layer Perceptron (MLP) to output a prediction vector of dimension $K=|\mathcal{P}|$, corresponding to the number of configurations in the portfolio. For instance $x_i$ and configuration $s_k$, the regression target is $r_{ik}=(t_{ik}-t_{i,\mathrm{default}})/t_{i,\mathrm{default}}$, where $t_{ik}$ and $t_{i,\mathrm{default}}$ are their precomputed solving times. We minimize Smooth L1 loss with $\beta=1$, averaged over instances and configurations. This normalization preserves the configuration ranking within each instance; lower predicted values indicate better configurations.

\begin{table*}[htbp]
    \centering
    {\fontsize{8.5}{10}\selectfont
    \caption{GNN feature summary used for our bipartite graph instance representation.}
    \label{tab:gnn_features}
    \begin{tabular}{llp{6.5cm}l}
    \toprule
    \textbf{Node/Edge Type} & \textbf{Feature Name} & \textbf{Description} & \textbf{Data Type} \\
    \midrule
    \multicolumn{4}{c}{\textit{Variable Node Features}} \\
    \midrule
    Variable & \texttt{type} & One-hot encoding of variable type (continuous, binary, integer) & Binary vector \\
    Variable & \texttt{coef} & Objective function coefficient ($c_j$) & Real \\
    Variable & \texttt{has\_bound} & Indicators for whether finite lower and upper bounds exist & Binary vector \\
    Variable & \texttt{bound\_val} & Values of the lower and upper bounds (if finite) & Real vector \\
    \midrule
    \multicolumn{4}{c}{\textit{Constraint Node Features}} \\
    \midrule
    Constraint & \texttt{rhs} & Right-hand side value of the constraint ($b_i$) & Real \\
    Constraint & \texttt{obj\_cos} & Cosine similarity with the objective function vector & Real \\
    \midrule
    \multicolumn{4}{c}{\textit{Edge Features}} \\
    \midrule
    Edge & \texttt{matrix\_coef} & Non-zero coefficient in the constraint matrix ($A_{ij}$) & Real \\
    \bottomrule
    \end{tabular}
    }
\end{table*}

\begin{table*}[htbp]
    \centering
    {\fontsize{8}{10}\selectfont
    \setlength{\tabcolsep}{6pt}
    \caption{Hyperparameters for the GNN selector architecture and training.}
    \label{tab:gnn_hyperparams}
    \begin{tabular}{llp{7.5cm}}
    \toprule
    \textbf{Category} & \textbf{Hyperparameter} & \textbf{Value} \\
    \midrule
    \multicolumn{3}{l}{\textit{Training Optimization}} \\
    \midrule
    Training & Max Epochs & $1000$ \\
    Training & Batch Size & $4$ instances per batch \\
    Training & Optimizer & Adam \\
    Training & Learning Rate & $1 \times 10^{-4}$ \\
    Training & LR Schedule & StepLR (step size = $50$ epochs, $\gamma=0.9$) \\
    Training & Loss Function & Smooth L1 Loss ($\beta=1$) \\
    \midrule
    \multicolumn{3}{l}{\textit{HGAT Architecture}} \\
    \midrule
    Model & Attention Variant & GATv2 (Heterogeneous) \\
    Model & Hidden Dimension ($d_h$) & $64$ \\
    Model & Attention Heads & $4$ (head dimension = $16$) \\
    Model & Message-Passing Layers ($L$) & $3$ \\
    Model & Edge Feature Dimension & $1$ (scaled matrix coefficient) \\
    Model & Normalization & GraphNorm (applied after each layer) \\
    Model & Global Pooling & Sum over variables + Sum over constraints (concatenated) \\
    Model & MLP Hidden Layers & $[128, 32]$ \\
    Model & Output Dimension & $K = |\mathcal{P}|$ (portfolio size) \\
    \bottomrule
    \end{tabular}
    }
\end{table*}

\subsection{Computational Cost and Deployment Overhead}
\label{app:offline-cost}

We report computational costs across all 12 datasets and
both solvers, separating offline portfolio discovery, label generation,
and selector training from online configuration selection.
For a given configuration, solver runs on different
instances do not depend on one another's results and can therefore
be executed in parallel.
Configuration evaluations and label generation use 20 parallel
single-thread CPU workers. SMAC search and GNN training are timed separately. Tables~\ref{tab:offline-cost-scip}
and~\ref{tab:offline-cost-gurobi} report computational costs by stage,
in hours.

\paragraph{Offline portfolio discovery.}
The standard setting consists of five SMAC rounds with two hours
per round, giving a total search budget of ten hours. Outside this
budget, we evaluate Default and ten initial configurations on the
discovery set, followed by one new configuration after each round
to update the portfolio. Tables~\ref{tab:offline-cost-scip}
and~\ref{tab:offline-cost-gurobi} report initialization evaluations
(Init.) and the five update evaluations (Updates) separately.

\paragraph{Label generation and selector training.}
The final portfolio's solving times on the training and validation
sets provide supervision for the selector. GNN training reads
cached labels without additional solver runs, and validation selects
the model checkpoint.

The training sets contain 20 instances for each
Re-optimization dataset and 100 instances for each of \texttt{nn}
and \texttt{load}. Train and Val. report the corresponding
label-generation costs; GNN reports training time per model. Final-portfolio evaluation on the test set (Test eval.)
is listed separately as experimental assessment cost, since it is
not used for portfolio discovery or selector training.

\begin{table}[htbp]

    \centering
    \caption{SCIP computational costs by stage, in hours.}
    \label{tab:offline-cost-scip}
    {\small
    \setlength{\tabcolsep}{3pt}
    \renewcommand{\arraystretch}{1.12}
    \begin{tabular}{@{}lrrrrrr@{}}
        \toprule
        & \multicolumn{2}{c}{Discovery evaluations}
        & \multicolumn{2}{c}{Label generation}
        & \shortstack{Selector\\training}
        & \shortstack{Test-set\\evaluation} \\
        \cmidrule(lr){2-3}\cmidrule(lr){4-5}
        Dataset & Init. & Updates & Train & Val. & GNN & Test eval. \\
        \midrule
        \texttt{bnd\_2} & $0.751 \pm 0.006$ & $0.268 \pm 0.045$ & $0.487 \pm 0.105$ & $0.138 \pm 0.030$ & 0.076 & $0.574 \pm 0.120$ \\
        \texttt{bnd\_3} & $1.253 \pm 0.002$ & $0.540 \pm 0.017$ & $0.595 \pm 0.133$ & $0.162 \pm 0.036$ & 0.070 & $0.722 \pm 0.154$ \\
        \texttt{rhs\_2} & $0.209 \pm 0.005$ & $0.066 \pm 0.001$ & $0.059 \pm 0.006$ & $0.016 \pm 0.003$ & 0.152 & $0.076 \pm 0.009$ \\
        \texttt{rhs\_4} & $0.239 \pm 0.009$ & $0.087 \pm 0.005$ & $0.077 \pm 0.014$ & $0.020 \pm 0.004$ & 0.152 & $0.102 \pm 0.017$ \\
        \texttt{obj\_1} & $0.707 \pm 0.041$ & $0.275 \pm 0.008$ & $0.329 \pm 0.231$ & $0.124 \pm 0.087$ & 0.072 & $0.728 \pm 0.497$ \\
        \texttt{rhs\_3} & $0.857 \pm 0.011$ & $0.262 \pm 0.017$ & $1.168 \pm 0.218$ & $0.290 \pm 0.074$ & 0.278 & $1.291 \pm 0.230$ \\
        \texttt{obj\_2} & $1.061 \pm 0.016$ & $0.424 \pm 0.022$ & $0.779 \pm 0.073$ & $0.201 \pm 0.020$ & 0.166 & $0.976 \pm 0.086$ \\
        \texttt{mix\_1} & $0.334 \pm 0.011$ & $0.111 \pm 0.006$ & $0.499 \pm 0.081$ & $0.109 \pm 0.022$ & 0.081 & $0.520 \pm 0.054$ \\
        \texttt{mix\_2} & $0.539 \pm 0.034$ & $0.197 \pm 0.007$ & $0.451 \pm 0.021$ & $0.113 \pm 0.001$ & 0.063 & $0.673 \pm 0.021$ \\
        \texttt{mix\_3} & $0.248 \pm 0.010$ & $0.053 \pm 0.004$ & $0.347 \pm 0.044$ & $0.090 \pm 0.017$ & 0.079 & $0.589 \pm 0.074$ \\
        \texttt{nn} & $0.607 \pm 0.020$ & $0.170 \pm 0.012$ & $1.124 \pm 0.517$ & $1.442 \pm 0.578$ & 0.571 & $1.464 \pm 0.590$ \\
        \texttt{load} & $2.934 \pm 0.050$ & $0.826 \pm 0.024$ & $3.307 \pm 0.185$ & $3.612 \pm 0.207$ & 0.723 & $3.782 \pm 0.228$ \\
        \bottomrule
    \end{tabular}
    }
\end{table}
\begin{table}[htbp]

    \centering
    \caption{Gurobi computational costs by stage, in hours.}
    \label{tab:offline-cost-gurobi}
    {\small
    \setlength{\tabcolsep}{3pt}
    \renewcommand{\arraystretch}{1.12}
    \begin{tabular}{@{}lrrrrrr@{}}
        \toprule
        & \multicolumn{2}{c}{Discovery evaluations}
        & \multicolumn{2}{c}{Label generation}
        & \shortstack{Selector\\training}
        & \shortstack{Test-set\\evaluation} \\
        \cmidrule(lr){2-3}\cmidrule(lr){4-5}
        Dataset & Init. & Updates & Train & Val. & GNN & Test eval. \\
        \midrule
        \texttt{bnd\_2} & $0.798 \pm 0.046$ & $0.361 \pm 0.021$ & $0.155 \pm 0.003$ & $0.037 \pm 0.001$ & 0.075 & $0.187 \pm 0.009$ \\
        \texttt{bnd\_3} & $0.827 \pm 0.044$ & $0.373 \pm 0.020$ & $0.166 \pm 0.037$ & $0.043 \pm 0.012$ & 0.070 & $0.215 \pm 0.040$ \\
        \texttt{rhs\_2} & $0.035 \pm 0.001$ & $0.009 \pm 0.000$ & $0.008 \pm 0.002$ & $0.002 \pm 0.001$ & 0.152 & $0.010 \pm 0.003$ \\
        \texttt{rhs\_4} & $0.030 \pm 0.002$ & $0.007 \pm 0.001$ & $0.007 \pm 0.002$ & $0.002 \pm 0.000$ & 0.152 & $0.008 \pm 0.001$ \\
        \texttt{obj\_1} & $0.149 \pm 0.010$ & $0.064 \pm 0.005$ & $0.046 \pm 0.009$ & $0.024 \pm 0.003$ & 0.071 & $0.134 \pm 0.021$ \\
        \texttt{rhs\_3} & $0.044 \pm 0.001$ & $0.011 \pm 0.001$ & $0.133 \pm 0.040$ & $0.014 \pm 0.005$ & 0.270 & $0.153 \pm 0.041$ \\
        \texttt{obj\_2} & $0.043 \pm 0.000$ & $0.011 \pm 0.001$ & $0.029 \pm 0.010$ & $0.005 \pm 0.001$ & 0.165 & $0.037 \pm 0.009$ \\
        \texttt{mix\_1} & $0.028 \pm 0.001$ & $0.006 \pm 0.000$ & $0.126 \pm 0.112$ & $0.035 \pm 0.030$ & 0.080 & $0.160 \pm 0.135$ \\
        \texttt{mix\_2} & $0.026 \pm 0.001$ & $0.007 \pm 0.001$ & $0.128 \pm 0.042$ & $0.026 \pm 0.012$ & 0.062 & $0.106 \pm 0.044$ \\
        \texttt{mix\_3} & $0.029 \pm 0.001$ & $0.011 \pm 0.001$ & $0.014 \pm 0.006$ & $0.005 \pm 0.001$ & 0.078 & $0.023 \pm 0.007$ \\
        \texttt{nn} & $0.048 \pm 0.001$ & $0.012 \pm 0.001$ & $0.096 \pm 0.046$ & $0.142 \pm 0.069$ & 0.565 & $0.160 \pm 0.057$ \\
        \texttt{load} & $0.060 \pm 0.001$ & $0.004 \pm 0.000$ & $0.034 \pm 0.002$ & $0.026 \pm 0.001$ & 0.714 & $0.026 \pm 0.002$ \\
        \bottomrule
    \end{tabular}
    }
\end{table}

\paragraph{CPU evaluation costs under the 10-hour discovery budget.}
For the additional experiments with a 10-hour total wall-clock
discovery budget, Table~\ref{tab:strict-budget-eval-cpu} reports
the recorded CPU costs of evaluating the ten initial configurations
and the five configurations produced after the discovery rounds.
The experiments cover all five Hard and both BenLOC datasets,
using both SCIP and Gurobi.

Table~\ref{tab:strict-budget-eval-cpu} reports cumulative CPU-hours
summed across individual solver runs.
The actual elapsed evaluation time is substantially shorter
than these reported CPU-hours, because LEAP executes evaluations
concurrently using 20 parallel single-thread CPU workers.
This parallelism exploits the independence of instance evaluations:
for a fixed configuration, evaluating one instance requires no
feedback from evaluations on other instances. The actual elapsed time of these evaluation batches is
included within the 10-hour total discovery budget,
together with SMAC search, and correspondingly reduces the time
available for SMAC.
Thus, LEAP exploits parallel evaluation to accommodate this
computational workload within the fixed elapsed-time budget.

\begin{table}[htbp]
\centering
\caption{CPU costs of initialization and inter-round evaluations
in the additional 10-hour discovery experiments.
Entries are mean (standard deviation) over three discovery
repetitions, in CPU-hours.
Init.\ covers the ten initial configurations;
Updates covers the five round-end configurations.}
\label{tab:strict-budget-eval-cpu}
{\small
\setlength{\tabcolsep}{4pt}
\renewcommand{\arraystretch}{1.12}
\begin{tabular}{@{}lrrrr@{}}
\toprule
& \multicolumn{2}{c}{SCIP}
& \multicolumn{2}{c}{Gurobi} \\
\cmidrule(lr){2-3}\cmidrule(lr){4-5}
Dataset & Init. & Updates & Init. & Updates \\
\midrule
\texttt{rhs\_3}
& 11.567 (0.019) & 4.038 (0.075)
& 0.551 (0.001) & 0.151 (0.014) \\
\texttt{obj\_2}
& 13.178 (0.239) & 4.696 (0.333)
& 0.514 (0.003) & 0.057 (0.021) \\
\texttt{mix\_1}
& 2.948 (0.501) & 0.690 (0.150)
& 0.384 (0.001) & 0.135 (0.013) \\
\texttt{mix\_2}
& 6.726 (0.019) & 2.307 (0.114)
& 0.271 (0.001) & 0.085 (0.009) \\
\texttt{mix\_3}
& 4.645 (1.267) & 1.447 (0.296)
& 0.353 (0.000) & 0.101 (0.011) \\
\texttt{nn}
& 8.026 (0.231) & 2.333 (0.409)
& 0.624 (0.038) & 0.189 (0.017) \\
\texttt{load}
& 43.171 (4.929) & 14.008 (1.627)
& 0.478 (0.000) & 0.075 (0.003) \\
\bottomrule
\end{tabular}
}
\end{table}

\paragraph{LLM usage.}
A complete five-round discovery procedure uses one initialization
call and five refinement calls. Based on saved prompt and response
lengths, we estimate the cost of one initialization plus five
refinement calls on \texttt{load} at approximately \$0.16 for SCIP
and \$0.15 for Gurobi.

\paragraph{Online configuration selection.}
Deployment requires neither additional LLM calls nor configuration
search or GNN training. For each new instance, LEAP constructs its
graph representation, performs one GNN forward pass, and runs the
solver with the selected configuration.
\textbf{Mean per-instance configuration selection
time is below one second on all 12 datasets for both solvers},
ranging from 0.061 to 0.916 seconds
(Table~\ref{tab:online-selection-cost}).

\begin{table}[htbp]
    \centering
    \caption{Mean online configuration selection time
    (seconds per instance), excluding the subsequent solver run.}
    \label{tab:online-selection-cost}
    {\small
    \setlength{\tabcolsep}{12pt}
    \renewcommand{\arraystretch}{1.12}
    \begin{tabular}{@{}lrr@{}}
        \toprule
        Dataset & SCIP & Gurobi \\
        \midrule
        \texttt{bnd\_2} & 0.064 & 0.064 \\
        \texttt{bnd\_3} & 0.067 & 0.067 \\
        \texttt{rhs\_2} & 0.141 & 0.140 \\
        \texttt{rhs\_4} & 0.146 & 0.143 \\
        \texttt{obj\_1} & 0.061 & 0.061 \\
        \texttt{rhs\_3} & 0.916 & 0.909 \\
        \texttt{obj\_2} & 0.236 & 0.263 \\
        \texttt{mix\_1} & 0.134 & 0.136 \\
        \texttt{mix\_2} & 0.427 & 0.419 \\
        \texttt{mix\_3} & 0.134 & 0.136 \\
        \texttt{nn} & 0.088 & 0.088 \\
        \texttt{load} & 0.235 & 0.233 \\
        \bottomrule
    \end{tabular}
    }
\end{table}

\subsection{Experiment Details of Baselines}
\label{Appendix:Experiment Setups:Baselines}

Configuration-search baselines receive the same ten-hour SMAC budget per benchmark. LLM-Cold-Start performs no SMAC search. Auxiliary evaluation and learning costs are accounted for separately, as described in Appendix~\ref{app:offline-cost}.

\subsubsection{Baselines for Overall Comparison}

\paragraph{Default solvers (Default).} SCIP 9.0.2 or Gurobi 12.0.3 with its out-of-the-box parameter configuration, serving as the reference for relative improvements.

\paragraph{DGCAC.} Deep Graph Clustering based Algorithm Configuration (DGCAC)~\cite{song2023instance} represents a state-of-the-art instance-specific AC approach. DGCAC models MIP instances as bipartite graphs and employs an auto-encoder to learn dense feature embeddings in an unsupervised manner. These embeddings are then clustered using the $k$-means algorithm to form homogeneous instance groups, followed by SMAC tuning for each cluster. 
We adapt DGCAC to each evaluated solver and use the corresponding solver's joint parameter space. We use five clusters and allocate two hours of SMAC search to each cluster, giving a total search budget of ten hours.

\paragraph{LLM-Cold-Start.} Following the validation-based approach of~\cite{lawless2025llms}, the LLM proposes ten configurations using problem descriptions and solver-parameter information. We choose the configuration with the lowest mean validation cost and apply that same configuration to every test instance. This baseline performs neither SMAC search nor instance-wise GNN selection.

\paragraph{Global-SMAC.} SMAC searches for one configuration that minimizes mean cost over $\mathcal{D}_{\mathrm{search}}$, using the full ten-hour budget. The resulting single configuration is fixed for test evaluation.

\paragraph{\leapNoBoth{}.} This variant corresponds to Hydra-style portfolio discovery~\cite{xu2011hydra}. The standard iterative discovery baseline starts from the corresponding solver's Default configuration and performs five sequential SMAC iterations of two hours each, without LLM initialization or space refinement.

\paragraph{\leapNoRefine{}.} An ablation variant of our method. It utilizes the LLM to generate the initial portfolio of 10 configurations (identical to our full method) but bypasses the iterative configuration space refinement.

\paragraph{\leapNoInit{}.} This variant starts from Default and uses LLM-driven space refinement between numerical searches, without LLM initialization. Together with \leapNoBoth{}, \leapNoRefine{}, and full LEAP, it forms the four-way component ablation.

\paragraph{Portfolio evaluation (PI).}
PI reports the mean of the per-instance minimum measured solving costs within a portfolio. It assesses portfolio quality independently of learned selection and provides a lower bound on solving time for that portfolio on the evaluated instances.

\subsection{Additional Evaluation Protocols}
\label{app:additional-evaluation-protocols}

\paragraph{Generalization to larger instances (RQ3).}
\label{app:cross-scale-generalization}
We transfer from the six-week \texttt{mix\_2} source domain to the 13- and 21-week target groups described in Appendix~\ref{app:cross-scale-instances}.
We evaluate LEAP and \leapNoBoth{} using Gurobi 12.0.3. For each method and random seed, we directly reuse the portfolio discovered on the source domain under the standard five-iteration, ten-hour SMAC search budget and its corresponding GNN checkpoint selected on the source validation set. Both the portfolio and the GNN remain fixed throughout target evaluation. No additional LLM calls, configuration search, GNN training, or model selection are performed on the target instances.

The 13- and 21-week groups use relative optimality gaps of 1\% and 5\%, respectively, with a 500-second solving limit for every configuration, including Default. Runs that reach the limit are assigned a cost of 500 seconds. We separately report Default, PI, and GNN solving times for each group. PI uses the best measured configuration cost for each instance within the fixed portfolio, assessing portfolio quality independently of selection. GNN performance uses the measured solving cost of the configuration selected by the source-trained model. For each of three random seeds, we average solving times over the nine instances in each group; Table~\ref{tab:sap-generalization} reports the mean and standard deviation across these three seed-level averages.

\paragraph{Effect of discovery iterations (RQ4).}
\label{app:iteration-protocol}
We compare five, seven, and nine discovery iterations on SCIP \texttt{load} and \texttt{rhs\_3}. Each iteration uses two hours of SMAC search, giving total search budgets of ten, fourteen, and eighteen hours. For each resulting portfolio, a separate GNN is trained using the settings in Appendix~\ref{Appendix:Experiment Setups:GNN Selector}, with its checkpoint selected on the validation set. Each setting uses three random seeds, and we report mean test solving time and improvement over Default under the standard evaluation protocol.

\newpage

\section{Benchmarks}
\label{Appendix:Benchmarks}
To evaluate our framework, we follow a consistent data utilization protocol across all datasets:
\begin{itemize}
    \item \textbf{Training Set:} The training set also serves as the discovery set, i.e., $\mathcal{D}_{\mathrm{search}}=\mathcal{D}_{\mathrm{train}}$. It is used for configuration search, portfolio updates, and refiner feedback, and subsequently for GNN training from precomputed configuration costs.
    \item \textbf{Validation Set:} This set selects the GNN checkpoint and, for LLM-Cold-Start, the single configuration to deploy.
    \item \textbf{Test Set:} This set is used solely for the final evaluation to report the performance of our framework on unseen instances.
\end{itemize}

To provide a comprehensive assessment across different difficulty levels and structural characteristics, we evaluate our framework on two categories of benchmarks: Re-optimization~\cite{bolusani2024mip} and BenLOC~\cite{li2025benloc}. Specifically, within the Re-optimization dataset, we further categorize the datasets into \emph{Easy} and \emph{Hard} groups based on their problem scale and the number of evolving components.

\paragraph{Re-optimization datasets.} 
Table~\ref{tab:reopt-datasets} summarizes the re-optimization benchmarks used in our experiments, including the size, domain/source, and which model components vary within each sequence. Here, \#Vars denotes the total number of variables (integer variables in parentheses), and \#Cons denotes the number of constraints. 
An \emph{X} indicates that the corresponding component changes across instances in the sequence. To analyze performance across different difficulty levels, we categorize the datasets into easy and hard groups. Easy datasets involve only a single varying component (e.g., objective coefficients), and have relatively small problem sizes, with no more than $1{,}457$ integer variables. The hard group includes datasets with larger problem sizes, changes to the constraint matrix, or simultaneous changes to multiple input components.

\begin{table*}[htbp]
\centering
\caption{Re-optimization benchmark datasets: size, source domain, and varying components. 
\#Vars: total number of variables (integer variables in parentheses). 
LO: variable lower bounds; UP: variable upper bounds; 
OBJ: objective coefficients; LHS: left-hand sides; 
RHS: right-hand sides; MAT: constraint matrix coefficients. \emph{X} indicates that the corresponding component varies within the instance sequence.}
\label{tab:reopt-datasets}
\setlength{\tabcolsep}{5pt}
{\fontsize{8}{10}\selectfont
\begin{tabular}{@{}l r r l c c c c c c@{}}
\toprule
Dataset & \#Vars & \#Constrs & Domain/Source & LO & UP & OBJ & LHS & RHS & MAT \\
\midrule
\multicolumn{10}{c}{\textit{Easy datasets}} \\
\midrule
\texttt{bnd\_2}    & 1758 (1457) & 351    & MIPLIB'17                & X & X & -- & -- & -- & -- \\
\texttt{bnd\_3}    & 1758 (1457) & 351    & MIPLIB'17                & X & X & -- & -- & -- & -- \\
\texttt{rhs\_2}    & 1000 (500)   & 1250    & Synthetic MILP            & -- & -- & -- & -- & X & -- \\
\texttt{rhs\_4}    & 1000 (500)   & 1250    & Synthetic MILP            & -- & -- & -- & X & X & -- \\
\texttt{obj\_1}    & 360 (360)   & 55    & Stochastic multi 0--1 knapsack & -- & -- & X & -- & -- & -- \\
\midrule
\multicolumn{10}{c}{\textit{Hard datasets}} \\
\midrule
\texttt{rhs\_3}    & 63009 (63009)   & 507    & MIPLIB'17                & -- & -- & -- & X & X & -- \\
\texttt{obj\_2}    & 747(355) & 26159    & MIPLIB'17      & -- & -- & X & -- & -- & -- \\
\texttt{mix\_1}  & 90895(60146)  & 33438   & Hydroelectric valley industrial use     & -- & -- & X & -- & X & -- \\
\texttt{mix\_2}  & 27712(400)  & 16288   & Multilevel supply chain     & X & X & -- & -- & X & X \\
\texttt{mix\_3}       & 7973 (5186) & 3558    & Hydro unit commitment & X & X & X & X & X & X \\
\bottomrule
\end{tabular}
}
\end{table*}

After the table, we provide detailed descriptions of each dataset, including how instances were generated and which variations are introduced:

\texttt{bnd\_2}:
Based on \texttt{csched007} (MIPLIB 2017). Instances are generated via random fixings of 15\%--25\% of the binary variables, selected uniformly with respect to the original instance.

\texttt{bnd\_3}:
Also based on \texttt{csched007}. Instances are generated via random fixings of 5\%--20\% of the binary variables (uniform selection).

\texttt{rhs\_2}:
Based on a synthetic MILP dataset. Instances are generated by taking a convex combination of two different RHS vectors.

\texttt{rhs\_4}:
Also based on the synthetic MILP dataset as in \texttt{rhs\_2}, but using a different pair of RHS vectors for the convex combination.

\texttt{obj\_1}:
Based on a stochastic multiple binary knapsack dataset. We consider one scenario at a time, yielding a series in which roughly one third of the objective vector (corresponding to $y$-variables) varies across instances.

\texttt{rhs\_3}:
Based on \texttt{glass4} (MIPLIB). Instances are generated by perturbing nonnegative LHS and RHS components via a discrete uniform distribution by up to $\pm 70\%$ of their values.

\texttt{obj\_2}:
Based on the instance \texttt{ci-s4} from the MIPLIB 2017 benchmark library. The instances are generated via random perturbations and random rotations of the objective vector.

\texttt{rhs\_obj(mix\_1)}:
Based on a hydroelectric valley (Ain River) industrial use case in France. Varying inputs include electricity prices (in the objective function) and the varying flows of the different affluents (in the RHS vector) of the river Ain.

\texttt{mat\_rhs\_bnd(mix\_2)}: Based on the MILP formulation of the multilevel supply chain of a fictitious cell phone company.

\texttt{mat\_rhs\_bnd\_obj (mix\_3)}:
Based on the hydro unit commitment (HUC) problem, corresponding to \texttt{mat\_rhs\_bnd\_obj\_series\_1} in the competition benchmark~\cite{bolusani2024mip}. Every input component (objective, bounds, sides, and matrix) may vary.

\paragraph{BenLOC datasets.} To comprehensively evaluate our proposed method, we benchmark our approach using the standardized environments provided by BenLOC~\cite{li2025benloc}, a comprehensive benchmark designed for learning to configure MIP optimizers. While BenLOC includes simpler tasks like Set Cover, we focus our analysis on \texttt{load\_balancing} and \texttt{nn\_verification}. These two datasets are chosen for their representativeness of real-world industrial challenges.

\texttt{load\_balancing:} Originally introduced in the NeurIPS 2021 Machine Learning for Combinatorial Optimization (ML4CO) competition \cite{gasse2022machine}, this dataset deals with apportioning workloads robustly, ensuring valid assignments even in the event of worker failures. Each instance is mathematically modeled as a MILP utilizing a bin-packing formulation. We utilize a subset of 300 instances from the BenLOC dataset. This subset comprises 100 instances from each of the predefined training, validation, and testing splits to preserve the original data distribution.
    
\texttt{nn\_verification:} Introduced by \cite{cheng2017maximum}, this dataset focuses on the formal verification of neural networks. The core objective is to verify whether an artificial neural network is robust against input perturbations, which is precisely encoded as a MIP problem. We utilize a subset of 300 instances from the BenLOC dataset. This subset comprises 100 instances from each of the predefined training, validation, and testing splits to preserve the original data distribution.

\subsection{Cross-Scale Generalization Instances}
\label{app:cross-scale-instances}

\paragraph{Source and target instances.}
We use the six-week \texttt{mix\_2} instances from the SAP mobile-phone supply-chain MILP benchmark as the source domain, corresponding to its \texttt{vary\_matrix\_rhs\_bounds} dataset. We select larger instances from its official \texttt{public\_mps} collection as the target domain. The 13- and 21-week groups contain six and ten discrete decision periods, respectively. Within each group, customer counts $\{35,50,65\}$ are combined with batch factors $\{1,2,3\}$, giving nine instances per group and eighteen target instances in total. This setting tests transfer under joint changes in planning horizon, discrete decision range, customer count, and batch factor.

The transfer and evaluation protocol is described in Appendix~\ref{app:cross-scale-generalization}.

\newpage

\section{LEAP Portfolio Discovery Algorithm}
\label{Appendix:Algorithm}
Algorithm~\ref{alg:llm_portfolio} instantiates the four steps in
Section~\ref{Section:Problem} with the Initializer and Refiner described in
Section~\ref{Section:Methodology_Discovery}.
For all portfolio evaluations, $c(\mathcal{P},x)=\min_{s\in\mathcal{P}}c(s,x)$;
previously measured configuration costs are reused.

\begin{algorithm}[htbp]
\caption{LEAP Portfolio Discovery Algorithm}
\label{alg:llm_portfolio}
\label{alg:llm_portfolio_overview}
\small
\begin{algorithmic}[1]
\STATE \textbf{Input:} Fixed base configuration space $\mathcal{S}$, problem context and parameter semantics,
$\mathcal{D}_{\mathrm{search}}$, cost $c$, configurator $\mathrm{SMAC}$, LLM,
initial candidate count $N_{\mathrm{init}}$, rounds $R$, per-round search budget $\tau$
\STATE \textbf{Output:} Configuration portfolio $\mathcal{P}^{(R)}$
\STATE \textbf{Step 1: Portfolio initialization}
\STATE $\mathcal{P}^{(0)}\leftarrow\{s_{\mathrm{default}}\}$;
evaluate Default on $\mathcal{D}_{\mathrm{search}}$ and initialize $\mathcal{H}^{(0)}$
\STATE $(s_1^{(0)},\ldots,s_{N_{\mathrm{init}}}^{(0)})
\leftarrow\mathrm{Init}_{\mathrm{LLM}}(\text{problem context},\text{parameter semantics},\mathcal{S})$
\FOR{each complete and admissible initial candidate $s$ in the returned order}
    \STATE Evaluate $s$ on $\mathcal{D}_{\mathrm{search}}$ and record costs in $\mathcal{H}^{(0)}$
    \IF{$\exists x\in\mathcal{D}_{\mathrm{search}}:\ c(s,x)<c(\mathcal{P}^{(0)},x)$}
        \STATE $\mathcal{P}^{(0)}\leftarrow\mathcal{P}^{(0)}\cup\{s\}$
    \ENDIF
\ENDFOR
\STATE $\mathcal{S}^{(0)}\leftarrow\mathcal{S}$
\FOR{$r=1$ \TO $R$}
    \STATE \textbf{Step 2: Search-space refinement}
    \STATE Query the Refiner with problem context, parameter semantics,
    $\mathcal{S}$, $\mathcal{S}^{(r-1)}$, $\mathcal{P}^{(r-1)}$, and $\mathcal{H}^{(r-1)}$
    \STATE Validate and apply its actions to obtain $\mathcal{S}^{(r)}$;
    invalid outputs leave $\mathcal{S}^{(r-1)}$ unchanged
    \STATE \textbf{Step 3: Complementary configuration search}
    \STATE $c_{\mathrm{eval}}(s,x\mid\mathcal{P}^{(r-1)})
    \leftarrow\min\{c(s,x),c(\mathcal{P}^{(r-1)},x)\}$
    \STATE Run $\mathrm{AC}$ within $\mathcal{S}^{(r)}$ for budget $\tau$ to minimize
    $\sum_{x\in\mathcal{D}_{\mathrm{search}}}c_{\mathrm{eval}}(s,x\mid\mathcal{P}^{(r-1)})$;
    obtain candidate $s^{(r)}$ and retain search feedback
    \STATE \textbf{Step 4: Portfolio and history update}
    \STATE Evaluate $s^{(r)}$ on $\mathcal{D}_{\mathrm{search}}$;
    $\mathcal{P}^{(r)}\leftarrow\mathcal{P}^{(r-1)}$
    \IF{$\exists x\in\mathcal{D}_{\mathrm{search}}:\ c(s^{(r)},x)<c(\mathcal{P}^{(r-1)},x)$}
        \STATE $\mathcal{P}^{(r)}\leftarrow\mathcal{P}^{(r-1)}\cup\{s^{(r)}\}$
    \ENDIF
    \STATE Extend $\mathcal{H}^{(r-1)}$ with refinement actions, SMAC search feedback,
    and candidate evaluations to obtain $\mathcal{H}^{(r)}$, regardless of admission
\ENDFOR
\STATE Sequentially remove redundant configurations from $\mathcal{P}^{(R)}$
while keeping it nonempty and preserving $c(\mathcal{P}^{(R)},x)$ for every $x\in\mathcal{D}_{\mathrm{search}}$
\STATE \textbf{return} $\mathcal{P}^{(R)}$
\end{algorithmic}
\end{algorithm}

Refinement allows up to four actions per round: \texttt{focus} only in round~1,
and \texttt{focus} or \texttt{expand} thereafter.
A \texttt{focus} action retains a nonempty strict subset of the current values;
an \texttt{expand} action retains all current values and restores choices from
the fixed original space. Unmentioned parameters remain unchanged.
Validation enforces valid parameter names, admissible values, and these set
relationships, so $\varnothing\neq\mathcal{S}^{(r)}\subseteq\mathcal{S}$ throughout.
The search budget $\tau$ covers configurator search; full discovery-set
evaluations outside that search are accounted for separately in
Appendix~\ref{app:offline-cost}.

\newpage
\section{LLM Prompt Example}
\label{Appendix:LLM Prompt Example}

In this section, we provide representative prompt--response excerpts from our
LLM-guided offline configuration discovery procedure. We use the SCIP
\texttt{load\_balancing} experiment as a running example because its dense
assignment structure, strong symmetry, and robustness constraints provide a
clear setting for illustrating solver configuration decisions. The following
subsections present the two LLM-assisted stages: (i) the Initializer, which
generates a diverse starting portfolio from the problem description and fixed
master configuration space, and (ii) the Refiner, which uses measured portfolio
and SMAC feedback to adapt the categorical working subspace searched in each
subsequent round. Both stages are performed offline; the LLM is not invoked
during online configuration selection or MILP solving.

\subsection{LLM Prompt Example: Configuration Portfolio Initialization}

\paragraph{Initial Portfolio Discovery Prompt.}
The following example is taken from the SCIP experiment on the
\texttt{load\_balancing} family. The initializer receives the MILP formulation,
the structural characteristics of the instance family, and the complete fixed
master configuration space. It is asked to propose a diverse initial portfolio;
it does not observe any solver measurements at this stage.
\begin{promptbox}
\textbf{(i) Task description.}
\begin{itemize}
  \item \textbf{System role:} You are an expert in MIP solvers and algorithm
  configuration.
  \item \textbf{Objective:} Analyze the supplied MILP family and generate
  exactly 10 diverse and complementary SCIP configurations for initializing a
  configuration portfolio.
  \item \textbf{Diversity requirement:} Cover distinct solver strategies, such
  as cut-oriented, heuristic-oriented, branching-oriented, presolve-oriented,
  and balanced configurations, while relating each strategy to the problem
  structure.
  \item \textbf{Validity requirement:} Use only parameters and categorical
  values from the supplied master space. Every configuration must contain every
  listed parameter exactly once.
  \item \textbf{Output format:} Return one JSON array only, with no prose outside
  JSON. Each item must contain \texttt{"id"}, \texttt{"strategy"},
  \texttt{"rationale"}, and a complete \texttt{"config"}. If exactly 10 valid
  configurations cannot be produced, return \texttt{[]}.
\end{itemize}

\textbf{(ii) Problem description.}
\begin{itemize}
  \item \textbf{Problem:} Robust load balancing with binary assignment
  decisions.
  \item \textbf{Dataset metadata:} The homogeneous family contains 2{,}286
  instances. The combinatorial structure is fixed, whereas job workloads and
  worker capacities vary across instances. The discovery set contains 100
  instances.
  \item \textbf{Structural characteristics:} Strong symmetry, a dense assignment
  matrix, bin-packing structure, and robustness constraints requiring
  feasibility after the loss of any single worker.
  \item \textbf{Objective:} Minimize the maximum normalized worker load,
  \(\min_{x,L} L\).
  \item \textbf{Core constraints:}
  \begin{itemize}
    \item job assignment:
    \(\sum_{m\in\mathcal M}x_{j,m}=1\), for every job \(j\);
    \item capacity:
    \(\sum_{j\in\mathcal J}w_jx_{j,m}\le C_mL\), for every worker \(m\);
    \item single-failure robustness constraints; and
    \item domains: \(x_{j,m}\in\{0,1\}\) and \(L\ge 0\).
  \end{itemize}
\end{itemize}

\textbf{(iii) Fixed master configuration space.}
\begin{itemize}
  \item The full prompt enumerates all 25 SCIP parameters, their descriptions,
  admissible categorical values, and defaults (Table~\ref{tab:scip-param-space-v4}).
  \item Representative entries are shown below:
  \begin{itemize}
    \item \texttt{separating/aggregation/freq}: allowed
    \texttt{[-1, 0, 1, 5, 10, 20]}, default \texttt{10};
    \item \texttt{separating/clique/freq}: allowed
    \texttt{[-1, 0, 1, 5, 10, 20]}, default \texttt{0};
    \item \texttt{branching/scorefunc}: allowed
    \texttt{["p", "s", "q"]}, default \texttt{"p"};
    \item \texttt{branching/scorefac}: allowed
    \texttt{[0.0, 0.167, 0.5, 0.75, 1.0]}, default \texttt{0.167};
    \item \texttt{heuristics/rins/freq}: allowed
    \texttt{[-1, 0, 1, 5, 10, 15, 20, 25]}, default \texttt{15}; and
    \item \texttt{presolving/maxrounds}: allowed
    \texttt{[-1, 0, 1, 5, 10, 20]}, default \texttt{-1}.
  \end{itemize}
\end{itemize}

\textbf{Required output schema.}
\begin{itemize}
  \item One JSON array containing exactly 10 items.
  \item Keys per item: \texttt{"id"}, \texttt{"strategy"},
  \texttt{"rationale"}, and \texttt{"config"}.
  \item Each \texttt{"config"} contains all 25 parameters and only admissible
  master-space values.
\end{itemize}
\end{promptbox}

\paragraph{LLM Initializer Output.}
The following is one item from the actual 10-configuration response. The
branching-oriented strategy is motivated by the dense, symmetric assignment
structure. All values belong to the fixed SCIP master space.

\begin{responsebox}
\begin{small}
\begin{verbatim}
[
  {
    "id": "branching_focused_3",
    "strategy": "branching-focused",
    "rationale": "Optimize branching decisions for the dense assignment matrix.",
    "config": {
      "separating/aggregation/freq": 10,
      "separating/clique/freq": 10,
      "separating/mcf/freq": 10,
      "separating/impliedbounds/freq": 10,
      "separating/cmir/freq": 10,
      "separating/strongcg/freq": 10,
      "separating/zerohalf/freq": 10,
      "separating/gomory/freq": 10,
      "separating/cgmip/freq": -1,
      "separating/oddcycle/freq": -1,
      "separating/rapidlearning/freq": 5,
      "branching/scorefunc": "q",
      "branching/scorefac": 1.0,
      "branching/preferbinary": true,
      "branching/lpgainnormalize": "d",
      "branching/delaypscostupdate": false,
      "heuristics/trivial/freq": 5,
      "heuristics/rins/freq": 10,
      "heuristics/proximity/freq": 5,
      "heuristics/pscostdiving/freq": 5,
      "heuristics/randrounding/freq": 5,
      "heuristics/alns/freq": 10,
      "presolving/maxrounds": 5,
      "presolving/maxrestarts": 5,
      "presolving/abortfac": 0.1
    }
  },
  ... nine additional configurations omitted for space ...
]
\end{verbatim}
\end{small}
\end{responsebox}

\subsection{LLM Prompt Example: Configuration-Space Refinement}

\paragraph{Adaptive Working-Subspace Refinement Prompt.}
Before each portfolio-construction round, the refiner selects a categorical
working subspace; it does not directly select a solver configuration. Standard
SMAC subsequently searches within the selected subspace. The example below is
the recorded SCIP \texttt{load\_balancing} call for seed 2, round 3.
For readability, we show selected context and summary fields rather than the
complete Refiner input.

\begin{promptbox}
\textbf{(i) Task description.}
\begin{itemize}
  \item \textbf{Objective:} Select the categorical working subspace for the next
  LEAP portfolio-construction round.
  \item \textbf{Fixed master-space rule:} Never create parameters or values. The
  same master space is shared by all methods.
  \item \textbf{Action budget:} Return between zero and four actions. In round 1,
  only \texttt{focus} is permitted; from round 2 onward, both \texttt{focus} and
  \texttt{expand} are permitted.
  \item \textbf{Focus:} The proposed values must be a non-empty strict subset of
  the parameter's current values.
  \item \textbf{Expand:} The proposed values must be a strict superset of the
  current values and a subset of the master values. Expansion must cite plateau,
  conflicting, or boundary-best evidence.
  \item \textbf{Evidence rule:} Read \texttt{evidence\_quality} before reasoning
  and treat per-value statistics as associative rather than causal evidence. If
  comparisons are uninformative, an action may rely only on an explicitly
  identified domain hypothesis.
  \item Unmentioned parameters remain unchanged. Never modify the cutoff, gap,
  thread count, tolerances, resource limits, stopping criteria, or logging.
\end{itemize}

\textbf{(ii) Recorded experiment context.}
\begin{small}
\begin{verbatim}
{
  "solver": "SCIP",
  "hydra_round_to_run": 3,
  "cutoff_seconds": 500.0,
  "gap": 0.05,
  "n_discovery_instances": 100,
  "objective": "mean_i min(current_portfolio_runtime_i, candidate_runtime_i); lower is better"
}
\end{verbatim}
\end{small}

\textbf{(iii) Evidence summary supplied to the refiner.}
\begin{itemize}
  \item Twelve measured non-default configurations, eight of which improved the
  portfolio, producing nine distinct portfolio means.
  \item Current portfolio mean: 123.681313 seconds; six of the 100 discovery
  instances remain at the 500-second cutoff.
  \item The preceding SMAC round made 245 target calls and evaluated 82 unique
  configurations.
  \item \texttt{comparative\_outcomes\_uninformative = false}; measured
  comparisons are available, although per-value associations are not causal.
\end{itemize}

\textbf{(iv) Relevant current and master values.}
\begin{small}
\begin{verbatim}
{
  "separating/aggregation/freq": {
    "current_values": [0, 1, 5],
    "master_values": [-1, 0, 1, 5, 10, 20]
  },
  "branching/scorefunc": {
    "current_values": ["p", "s"],
    "master_values": ["p", "s", "q"]
  }
}
\end{verbatim}
\end{small}

\textbf{Required output schema.}
\begin{small}
\begin{verbatim}
{"actions":[{"parameter":"exact name",
             "operation":"focus|expand",
             "values":[],
             "reason":"short evidence-based reason",
             "evidence":["context.path"]}],
 "round_rationale":"short"}
\end{verbatim}
\end{small}
\end{promptbox}

\paragraph{LLM Refiner Output (Seed 2, Round 3).}
The recorded response performs two reversible expansions. It introduces no
new categorical value outside the fixed base configuration space. To
avoid overlong verbatim lines, the free-text reasons and evidence paths below
are shortened for display.

\begin{responsebox}
\begin{small}
\begin{verbatim}
{
  "actions": [
    {
      "parameter": "separating/aggregation/freq",
      "operation": "expand",
      "values": [0, 1, 5, 10],
      "reason": "Plateau evidence supports testing a higher frequency.",
      "evidence": ["recent_smac_evidence...aggregation/freq"]
    },
    {
      "parameter": "branching/scorefunc",
      "operation": "expand",
      "values": ["p", "s", "q"],
      "reason": "Boundary-best and conflicting evidence support restoring 'q'.",
      "evidence": ["recent_smac_evidence...branching/scorefunc"]
    }
  ],
  "round_rationale": "Expand using plateau and boundary evidence."
}
\end{verbatim}
\end{small}
\end{responsebox}

\newpage
\section{Additional Experiment Results}
\label{Appendix:Additional Experiment Results}

\subsection{Test Solving Performance}
\label{app:test-time-std}

Tables~\ref{tab:test-time-baselines-std}
and~\ref{tab:test-time-ablations-std} report test solving times for the
baselines and component ablations, with standard deviations across
three random seeds for the search-based methods. Search-based methods
use ten hours of SMAC search, while Cold-Start performs no SMAC search.
LEAP and its ablations use GNN configuration selection.

\begin{table}[htbp]
\centering
\caption{Test solving times (s): baseline comparison.
For DGCAC, Global-SMAC, and LEAP, entries are means over
three random seeds, with standard deviations in parentheses. Lower is better; bold marks the
lowest displayed mean among the methods in this table.}
\label{tab:test-time-baselines-std}
{\small
\setlength{\tabcolsep}{2.5pt}
\renewcommand{\arraystretch}{1.08}
\begin{tabular}{@{}lrrrrr@{}}
\toprule
Dataset & Default & DGCAC & Global-SMAC & Cold-Start & LEAP \\
\midrule
\multicolumn{6}{c}{\textit{SCIP}} \\
\midrule
\texttt{bnd\_2} & 248.7 & 259.9 (7.0) & 201.5 (38.6) & 270.4 & \textbf{195.6 (19.8)} \\
\texttt{bnd\_3} & 420.2 & 408.1 (0.4) & \textbf{379.9 (60.5)} & 408.6 & 394.3 (5.1) \\
\texttt{rhs\_2} & 92.1 & 61.7 (15.8) & 66.9 (3.9) & 54.3 & \textbf{52.2 (1.7)} \\
\texttt{rhs\_4} & 89.5 & 84.0 (2.1) & 67.5 (3.1) & 99.1 & \textbf{59.5 (3.8)} \\
\texttt{obj\_1} & 465.8 & 436.6 (12.4) & 415.7 (56.0) & 463.7 & \textbf{399.6 (10.8)} \\
\addlinespace[4pt]
\texttt{rhs\_3} & 325.4 & 327.1 (27.8) & 317.4 (39.3) & 299.5 & \textbf{290.7 (29.3)} \\
\texttt{obj\_2} & 392.3 & 398.4 (20.6) & 364.5 (2.0) & 394.8 & \textbf{364.3 (11.5)} \\
\texttt{mix\_1} & 191.0 & 154.2 (36.4) & 146.3 (32.1) & 125.9 & \textbf{125.3 (14.2)} \\
\texttt{mix\_2} & 285.7 & 264.0 (5.5) & \textbf{259.2 (1.3)} & 273.9 & 264.4 (3.1) \\
\texttt{mix\_3} & 98.0 & 91.4 (33.2) & 95.3 (3.1) & 134.5 & \textbf{86.0 (1.3)} \\
\addlinespace[4pt]
\texttt{nn} & 77.4 & 65.6 (6.7) & 72.3 (8.5) & 81.9 & \textbf{52.9 (9.1)} \\
\texttt{load} & 250.7 & 348.6 (101.9) & 241.9 (9.0) & 243.9 & \textbf{217.7 (9.2)} \\
\midrule
\multicolumn{6}{c}{\textit{Gurobi}} \\
\midrule
\texttt{bnd\_2} & 271.5 & 251.8 (10.1) & \textbf{249.6 (0.7)} & 282.8 & 269.3 (13.1) \\
\texttt{bnd\_3} & 277.0 & 273.8 (19.7) & 263.1 (15.1) & 273.3 & \textbf{258.5 (24.7)} \\
\texttt{rhs\_2} & 14.2 & 10.3 (3.2) & 11.1 (2.2) & 7.5 & \textbf{6.1 (0.4)} \\
\texttt{rhs\_4} & 15.1 & 9.7 (0.5) & 12.6 (3.1) & 7.5 & \textbf{5.2 (0.3)} \\
\texttt{obj\_1} & 109.4 & \textbf{98.9 (20.0)} & 105.3 (5.3) & 99.0 & 103.7 (0.5) \\
\addlinespace[4pt]
\texttt{rhs\_3} & 23.7 & 23.0 (13.5) & 25.8 (8.9) & 23.5 & \textbf{22.9 (8.6)} \\
\texttt{obj\_2} & 27.7 & 28.3 (1.8) & 25.7 (0.1) & 13.1 & \textbf{1.5 (0.6)} \\
\texttt{mix\_1} & 12.6 & 13.6 (0.0) & 12.2 (0.0) & 13.4 & \textbf{12.0 (0.4)} \\
\texttt{mix\_2} & 59.0 & 47.8 (9.5) & 45.7 (17.1) & 23.3 & \textbf{22.5 (11.3)} \\
\texttt{mix\_3} & 9.5 & 8.8 (2.3) & 8.6 (0.1) & 11.7 & \textbf{6.6 (1.3)} \\
\addlinespace[4pt]
\texttt{nn} & 6.2 & 5.1 (1.2) & 5.2 (0.7) & 5.6 & \textbf{4.6 (0.9)} \\
\texttt{load} & 14.9 & 3.5 (4.0) & 1.3 (0.4) & 2.1 & \textbf{0.8 (0.1)} \\
\bottomrule
\end{tabular}
}
\end{table}

\begin{table}[htbp]
\centering
\caption{Test solving times (s): component ablations.
All four methods use GNN configuration selection. Entries are means
over three random seeds, with standard deviations in parentheses.
Both denotes Init and Refine. Lower is better; bold marks the lowest
displayed mean among the four methods.}
\label{tab:test-time-ablations-std}
{\small
\setlength{\tabcolsep}{7pt}
\renewcommand{\arraystretch}{1.08}
\begin{tabular}{@{}lrrrr@{}}
\toprule
Dataset & w/o Both & w/o Refine & w/o Init & LEAP \\
\midrule
\multicolumn{5}{c}{\textit{SCIP}} \\
\midrule
\texttt{bnd\_2} & 212.9 (42.5) & 218.1 (49.5) & 228.0 (19.4) & \textbf{195.6 (19.8)} \\
\texttt{bnd\_3} & 390.9 (24.9) & \textbf{383.2 (17.1)} & 403.1 (17.0) & 394.3 (5.1) \\
\texttt{rhs\_2} & 60.6 (2.3) & 53.3 (2.6) & 60.4 (1.5) & \textbf{52.2 (1.7)} \\
\texttt{rhs\_4} & 65.1 (2.1) & 62.9 (4.4) & 62.8 (0.4) & \textbf{59.5 (3.8)} \\
\texttt{obj\_1} & 412.1 (11.4) & 414.4 (21.8) & \textbf{392.1 (49.0)} & 399.6 (10.8) \\
\addlinespace[4pt]
\texttt{rhs\_3} & 313.1 (12.8) & 297.4 (34.9) & 321.7 (7.3) & \textbf{290.7 (29.3)} \\
\texttt{obj\_2} & 383.7 (10.5) & 365.5 (14.4) & 387.0 (6.1) & \textbf{364.3 (11.5)} \\
\texttt{mix\_1} & 155.7 (10.5) & 150.9 (18.4) & 156.3 (36.9) & \textbf{125.3 (14.2)} \\
\texttt{mix\_2} & 285.8 (3.1) & 268.1 (2.2) & 297.5 (21.2) & \textbf{264.4 (3.1)} \\
\texttt{mix\_3} & 111.8 (34.7) & 98.8 (8.3) & 99.6 (15.2) & \textbf{86.0 (1.3)} \\
\addlinespace[4pt]
\texttt{nn} & 58.9 (2.7) & 55.8 (11.6) & 60.5 (10.7) & \textbf{52.9 (9.1)} \\
\texttt{load} & 252.3 (19.3) & 241.1 (15.7) & 235.5 (10.2) & \textbf{217.7 (9.2)} \\
\midrule
\multicolumn{5}{c}{\textit{Gurobi}} \\
\midrule
\texttt{bnd\_2} & 270.2 (10.3) & 271.5 (13.0) & 274.3 (6.6) & \textbf{269.3 (13.1)} \\
\texttt{bnd\_3} & 278.4 (24.2) & 261.2 (24.1) & 277.3 (25.7) & \textbf{258.5 (24.7)} \\
\texttt{rhs\_2} & 6.6 (0.7) & 6.4 (0.7) & 6.2 (0.4) & \textbf{6.1 (0.4)} \\
\texttt{rhs\_4} & 6.2 (0.7) & 6.0 (0.4) & 6.2 (0.2) & \textbf{5.2 (0.3)} \\
\texttt{obj\_1} & 109.2 (0.6) & 108.2 (2.1) & 114.7 (8.2) & \textbf{103.7 (0.5)} \\
\addlinespace[4pt]
\texttt{rhs\_3} & 25.1 (10.9) & 34.8 (19.6) & 31.5 (11.5) & \textbf{22.9 (8.6)} \\
\texttt{obj\_2} & 4.1 (5.9) & 5.3 (7.8) & \textbf{1.2 (0.6)} & 1.5 (0.6) \\
\texttt{mix\_1} & 12.3 (0.4) & 13.4 (0.7) & 12.6 (2.5) & \textbf{12.0 (0.4)} \\
\texttt{mix\_2} & 26.6 (32.1) & 24.7 (14.8) & 40.4 (29.9) & \textbf{22.5 (11.3)} \\
\texttt{mix\_3} & 13.1 (12.6) & 7.7 (1.8) & 15.0 (14.0) & \textbf{6.6 (1.3)} \\
\addlinespace[4pt]
\texttt{nn} & 5.1 (1.3) & 4.9 (3.2) & 5.9 (1.1) & \textbf{4.6 (0.9)} \\
\texttt{load} & 0.9 (0.4) & \textbf{0.8 (0.1)} & 0.9 (0.2) & \textbf{0.8 (0.1)} \\
\bottomrule
\end{tabular}
}
\end{table}

\clearpage

\subsection{Portfolio Quality on the Test Set}
\label{app:test-portfolio-quality}

We further evaluate the final portfolios using PI on the test set.
Unlike RQ2, which examines the discovery process on $\mathcal{D}_{\mathrm{search}}$,
this evaluation fixes each portfolio after discovery and takes its lowest
measured solving time for each test instance. It therefore excludes selector
errors and directly assesses portfolio quality on unseen instances.
Table~\ref{tab:test-portfolio-pi} reports mean PI times and sample standard
deviations over three random seeds.

\textbf{Portfolio gains from LLM guidance extend to unseen instances.}
Compared with the variant without either LLM component, full LEAP achieves
lower PI times on 11 of 12 SCIP benchmarks and all 12 Gurobi benchmarks.
On \texttt{load}, full LEAP outperforms both single-component variants for both solvers. Although the benefits of each component vary across benchmarks, these
test-set results support the contributions of knowledge-guided initialization and feedback-driven space refinement to portfolio quality, independently of
whether a downstream selector fully realizes those gains.

\begin{table}[htbp]
\centering
\caption{Test-set PI time (s) of the final configuration portfolios.
Portfolio results are means over three seeds, with std. dev. in parentheses.
Default reports the default solver's mean test time, as in the main tables.
Lower is better; bold marks the lowest unrounded mean among the four methods.
The w/o columns denote LEAP ablations; Both means Init and Refine.}
\label{tab:test-portfolio-pi}
{\small
\setlength{\tabcolsep}{5pt}
\renewcommand{\arraystretch}{1.02}
\begin{tabular}{@{}lrrrrr@{}}
\toprule
Dataset & Default & w/o Both & w/o Refine & w/o Init & LEAP \\
\midrule
\multicolumn{6}{c}{\textit{SCIP}} \\
\midrule
\texttt{bnd\_2} & 248.7 & 193.4 (26.9) & \textbf{173.6 (18.1)} & 218.6 (10.9) & 179.0 (11.7) \\
\texttt{bnd\_3} & 420.2 & 383.0 (24.4) & \textbf{370.4 (12.9)} & 385.9 (16.0) & 384.4 (4.4) \\
\texttt{rhs\_2} & 92.1 & 58.7 (2.2) & 52.1 (2.5) & 58.0 (0.6) & \textbf{50.7 (2.3)} \\
\texttt{rhs\_4} & 89.5 & 59.4 (2.7) & 60.3 (2.3) & 58.9 (2.4) & \textbf{55.8 (3.7)} \\
\texttt{obj\_1} & 465.8 & 377.3 (10.1) & 399.5 (11.5) & \textbf{371.3 (41.1)} & 374.9 (28.2) \\
\addlinespace[3pt]
\texttt{rhs\_3} & 325.4 & 194.0 (1.8) & 158.4 (3.5) & 198.4 (9.0) & \textbf{147.8 (6.9)} \\
\texttt{obj\_2} & 392.3 & 356.5 (10.3) & 322.9 (5.6) & 353.2 (11.9) & \textbf{316.1 (18.5)} \\
\texttt{mix\_1} & 191.0 & 67.2 (19.8) & 41.9 (3.3) & 63.0 (13.7) & \textbf{39.7 (1.9)} \\
\texttt{mix\_2} & 285.7 & 212.9 (18.4) & 210.9 (2.7) & 202.5 (25.5) & \textbf{177.8 (13.0)} \\
\texttt{mix\_3} & 98.0 & 66.2 (6.2) & \textbf{57.5 (4.2)} & 64.7 (7.4) & 58.3 (5.2) \\
\addlinespace[3pt]
\texttt{nn} & 77.4 & 39.7 (3.3) & 32.4 (3.7) & 36.0 (9.0) & \textbf{30.5 (3.1)} \\
\texttt{load} & 250.7 & 158.8 (19.0) & 150.2 (17.3) & 144.5 (0.9) & \textbf{130.2 (2.7)} \\
\midrule
\multicolumn{6}{c}{\textit{Gurobi}} \\
\midrule
\texttt{bnd\_2} & 271.5 & 270.2 (10.3) & 270.3 (13.8) & 269.3 (6.6) & \textbf{267.0 (12.0)} \\
\texttt{bnd\_3} & 277.0 & 278.4 (24.2) & 261.2 (24.1) & 277.3 (25.6) & \textbf{258.5 (24.7)} \\
\texttt{rhs\_2} & 14.2 & 6.6 (0.7) & 6.0 (0.4) & 6.1 (0.4) & \textbf{5.9 (0.3)} \\
\texttt{rhs\_4} & 15.1 & 6.2 (0.6) & 5.9 (0.3) & 5.8 (0.5) & \textbf{5.2 (0.3)} \\
\texttt{obj\_1} & 109.4 & 107.0 (4.4) & \textbf{98.8 (1.7)} & 105.8 (4.0) & 100.2 (6.5) \\
\addlinespace[3pt]
\texttt{rhs\_3} & 23.7 & 7.2 (0.9) & \textbf{5.2 (0.6)} & 6.9 (0.7) & 5.7 (1.4) \\
\texttt{obj\_2} & 27.7 & 2.9 (3.9) & 2.9 (3.7) & \textbf{1.2 (0.7)} & 1.4 (0.7) \\
\texttt{mix\_1} & 12.6 & 10.7 (0.1) & 10.3 (1.0) & 10.7 (1.2) & \textbf{10.2 (0.5)} \\
\texttt{mix\_2} & 59.0 & 4.6 (0.9) & 3.5 (0.4) & 5.8 (1.0) & \textbf{3.5 (0.3)} \\
\texttt{mix\_3} & 9.5 & 4.3 (0.8) & 4.0 (1.0) & 4.3 (1.3) & \textbf{3.8 (0.3)} \\
\addlinespace[3pt]
\texttt{nn} & 6.2 & 2.4 (0.1) & 2.3 (0.3) & 2.2 (0.6) & \textbf{2.1 (0.3)} \\
\texttt{load} & 14.9 & 0.7 (0.0) & 0.7 (0.0) & 0.7 (0.0) & \textbf{0.6 (0.1)} \\
\bottomrule
\end{tabular}
}
\end{table}

\clearpage
\subsection{Solve Rates}
\label{app:solve-rates}
\label{Appendix:Additional Experiment Results:timeout}

To examine performance on challenging benchmarks, we focus on the seven SCIP
datasets where Default solves fewer than 90\% of test instances within the
500-second limit. Default solve rates range from 39.7\% to 84.0\%, indicating
that a substantial fraction of instances remain unsolved under the prescribed
optimality tolerances.
Table~\ref{tab:solve-rate} reports the percentage of test instances solved
within 500 seconds, averaged over three random seeds, with sample standard
deviations. Success requires a 5\% relative optimality gap for
\texttt{load} and optimality for the other benchmarks.
LEAP achieves higher solve rates than Default on all seven reported SCIP
benchmarks. For example, solve rates increase from 84.0\% to 97.3\%
on \texttt{mix\_1} and from 42.0\% to 66.7\% on \texttt{obj\_1},
improvements of 13.3 and 24.7 percentage points, respectively.
LEAP also achieves higher solve rates than Global-SMAC on six of these
benchmarks. These results show that LEAP not only reduces average solving
time but also enables more instances to be solved within the same time limit.

\begin{table}[htbp]
\centering
\caption{Test-set solve rate (\%) under the 500-second limit on SCIP.
Values are means over three seeds, with std. dev. in parentheses; higher is better.
Bold marks the highest mean solve rate in each row.}
\label{tab:solve-rate}
\label{tab:timeout_rate}
{\small
\setlength{\tabcolsep}{8pt}
\renewcommand{\arraystretch}{1.05}
\begin{tabular}{@{}lcccc@{}}
\toprule
Dataset & Default & DGCAC & Global-SMAC & LEAP \\
\midrule
\multicolumn{5}{c}{\textit{SCIP}} \\
\midrule
\texttt{bnd\_3} & 39.7 (7.5) & 44.0 (0.0) & 42.7 (10.5) & \textbf{45.3 (8.3)} \\
\texttt{obj\_1} & 42.0 (3.5) & 62.7 (10.1) & 62.7 (2.3) & \textbf{66.7 (13.1)} \\
\addlinespace[3pt]
\texttt{rhs\_3} & 64.0 (0.0)  & 62.7 (4.6) & 58.7 (4.6) & \textbf{64.7 (6.1)} \\
\texttt{obj\_2} & 60.0 (3.6) & 54.7 (6.1) & \textbf{69.3 (2.3)} & 65.7 (6.2)\\
\texttt{mix\_1} & 84.0 (0.0) & 92.0 (6.9) & 92.0 (6.9)& \textbf{97.3 (2.3)} \\
\texttt{mix\_2} & 80.0 (0.0) & 74.7 (2.3) & 80.0 (0.0) & \textbf{82.0 (6.0)}\\
\addlinespace[3pt]
\texttt{load} & 64.0 (0.0) & 62.5 (3.4) & 67.7 (6.4) & \textbf{68.3 (2.1)} \\
\bottomrule
\end{tabular}
}
\end{table}

\clearpage
\section{Limitations}
\label{Appendix:limitations_and_impacts}

\begin{itemize}
    \item \textbf{Configuration-space coverage.} LEAP is evaluated within predefined discrete configuration spaces. The Refiner adjusts the working subspace only within these fixed boundaries for fair comparison with baselines; it does not introduce new parameters or values. Extending discovery to broader parameter sets and finer-grained domains remains an important direction for future work.

    \item \textbf{Offline computational cost.} LLM guidance does not replace solver evaluations. More expensive instances and larger discovery sets can therefore increase the cost of constructing a portfolio. These costs are incurred offline; deployment requires neither further LLM calls nor configuration search. Appendix~\ref{app:offline-cost} reports the discovery and deployment costs separately.

    \item \textbf{Scope of generalization.} Our cross-scale evaluation transfers portfolios and selectors within the \texttt{mix\_2} problem family. These results support transfer to larger instances in this setting, but do not establish generalization to arbitrary problem families or distribution shifts. Broader transfer evaluations remain necessary.
\end{itemize}